\documentclass{article}

\PassOptionsToPackage{numbers, compress}{natbib}

\PassOptionsToPackage{table}{xcolor}

\usepackage[main, final]{neurips_2026}

\usepackage[utf8]{inputenc}
\usepackage[T1]{fontenc}

\usepackage{graphicx}
\usepackage{subcaption}
\usepackage{multirow}
\usepackage{booktabs}
\usepackage{xcolor}
\usepackage{wrapfig}
\usepackage{caption}
\usepackage{pifont}
\usepackage{amsmath}
\usepackage{amssymb}
\usepackage{amsfonts}
\usepackage{mathtools}
\usepackage{amsthm}
\usepackage{nicefrac}

\usepackage{algorithm}
\usepackage{algorithmic}

\usepackage{enumitem}
\usepackage{pifont}
\usepackage[most]{tcolorbox}
\usepackage{soul}
\usepackage{tabularx}

\usepackage[textsize=tiny]{todonotes}

\usepackage{url}
\usepackage{hyperref}
\usepackage[capitalize,noabbrev]{cleveref}
\newcommand{\circnum}[1]{\ding{\numexpr171+#1\relax}}
\definecolor{algocomment}{HTML}{5B9BD5}
\definecolor{oursbg}{RGB}{226,238,250}   
\definecolor{secbg}{gray}{0.75}    

\theoremstyle{plain}

\theoremstyle{definition}

\theoremstyle{remark}

\newcommand{\xmark}{\ding{55}}
\definecolor{BestBlue}{RGB}{198,225,247}
\definecolor{SecondBlue}{RGB}{225,241,253}

\newcommand{\bestcell}[1]{\cellcolor{BestBlue}\textbf{#1}}
\newcommand{\secondcell}[1]{\cellcolor{SecondBlue}{#1}}

\title{Spectral Energy Allocation Enables Source-Free Domain Adaptation in Time Series Forecasting}

\author{%
  \textbf{Zhimin Mei}$^{1}$\quad
  \textbf{Gezheng Xu}$^{1,}$\thanks{Corresponding author.}\quad
  \textbf{Mohammad Hossein Moslemi}$^{1}$\quad
  \textbf{Ruiyi Fang}$^{1}$ \\
  \textbf{Nima Hosseini Dashtbayaz}$^{1}$\quad
  \textbf{Ziyan Wang}$^{1}$\quad
  \textbf{Jincheng Zhou}$^{1}$\quad
  \textbf{Haolin Jiang}$^{1}$\\
  \textbf{Song Tang}$^{2}$\quad
  \textbf{Charles Ling}$^{1}$\quad
  \textbf{Boyu Wang}$^{1,3}$\\
  \textsuperscript{1}Western University, London, ON, Canada \\
  \textsuperscript{2}University of Shanghai for Science and Technology, Shanghai, China\\
  \textsuperscript{3}Vector Institute, Toronto, ON, Canada\\
  \texttt{\{zmei22,gxu86,mohammad.moslemi,rfang32\}@uwo.ca}, \\
  \texttt{\{nhosse5,zwan3444,jzhou774,hjian224,charles.ling\}@uwo.ca}, \\
  \texttt{tangs@usst.edu.cn \quad bwang@csd.uwo.ca}
}

\begin{document}

\maketitle

\begin{abstract}
Source-free domain adaptation (SFDA) adapts a pre-trained source model to an unlabeled target domain without access to source data. However, existing SFDA studies have predominantly focused on classification tasks, leaving time series forecasting (TSF), a fundamentally different problem with continuous outputs and complex temporal dependencies, largely unexplored. In this work, we identify unique characteristics and key challenges of SFDA in TSF: 1) forecasting labels correspond to future temporal segments of the same underlying signal, enabling us to split target input and construct a self-supervised learning task, thereby training an accurate short-term forecasting model to provide high-quality pseudo-labels; 2) however, such supervision remains inherently \textit{local} rather than \textit{global} for long-horizon source model adaptation. To fill this gap, we propose the notion of Spectral Energy Allocation (SEA) pattern, defined over a short-long signal pair. The SEA pattern provides a structured correspondence that bridges signals across different temporal horizons, enabling reliable short-horizon pseudo-labels to guide long-horizon adaptation. Extensive experiments demonstrate that our method substantially outperforms baselines across different forecasting backbones.
\end{abstract}


\section{Introduction}

Time series forecasting (TSF) plays a crucial role across various real-world domains, including weather~\cite{wu2023interpretable,ravuri2021skilful,fuintegration,he2025radarqa}, traffic~\cite{kong2024spatio,fang2025efficient,yue2025freeformer,ma2025less}, and finance~\cite{HuangCQ24FTS-Diffusion,xia2024ci,hu2025fintsb}, where accurate forecasting facilitates informed decision-making. Recently, numerous TSF deep models have been proposed to capture intricate patterns in time series data~\cite{zeng2023transformers, zhou2021informer,zhou2022fedformer,liu2023itransformer, nie2022time,qiu2024tfb,fu2025selective,wang2025time,ma2025timepro}. However, training such models relies heavily on a large amount of annotated data~\cite{gonen2025time}, and their performance can degrade substantially when deployed in target environments exhibiting distribution shifts~\cite{NEURIPS2022_f0e91b13}.
A promising solution for this challenge is source-free domain adaptation (SFDA), which adapts a model pre-trained on source domain to an unlabeled target domain without access to source data~\cite{liang2020we,qu2024lead}. For instance, a neurophysiological signal forecasting model trained in a resource-rich hospital can be adapted to support seizure anticipation in a rural hospital~\cite{khambhati2024hippocampal,brake2024neurophysiological}, where labeled data are scarce or unavailable.

However, existing SFDA methods are primarily designed for classification tasks, including time series classification, by exploiting the clustered structure of feature representations induced by categorical outputs~\cite{ragab2023source, gong2025temporal, hwang2024sfda2,xu2025unraveling}. By contrast, such characteristics are no longer present in TSF, as both inputs and outputs are continuous sequences with complex temporal dependencies, leading to poor adaptation performance with existing SFDA methods.

\begin{figure*}[t]
    \captionsetup[subfigure]{justification=centering,singlelinecheck=false}
    \centering

    \begin{subfigure}[t]{0.24\textwidth}
        \centering
        \includegraphics[width=\linewidth]{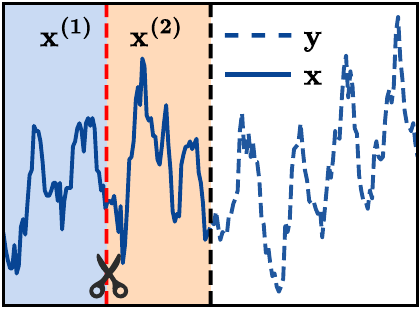}
        \caption{self-supervised model $g_T$ training task}
        \label{fig:train}
    \end{subfigure}
    \hfill
    \begin{subfigure}[t]{0.24\textwidth}
        \centering
        \includegraphics[width=\linewidth]{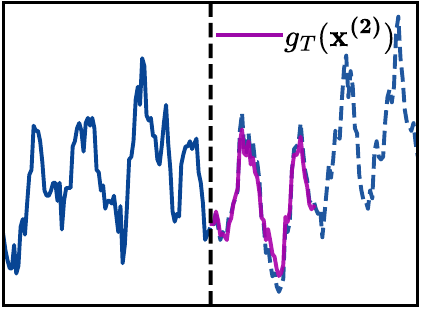}
        \caption{high-quality pseudo labels from $g_T$}
        \label{fig:onestep}
    \end{subfigure}
    \hfill
    \begin{subfigure}[t]{0.24\textwidth}
        \centering
        \includegraphics[width=\linewidth]{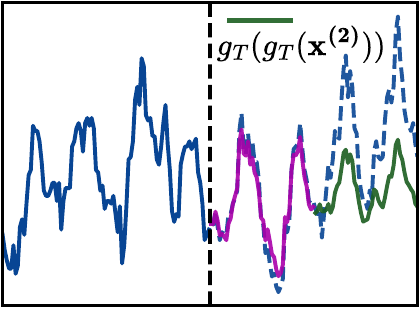}
        \caption{error accumulation phenomenon}
        \label{fig:twostep}
    \end{subfigure}
    \hfill
    \begin{subfigure}[t]{0.24\textwidth}
        \centering
        \includegraphics[width=\linewidth]{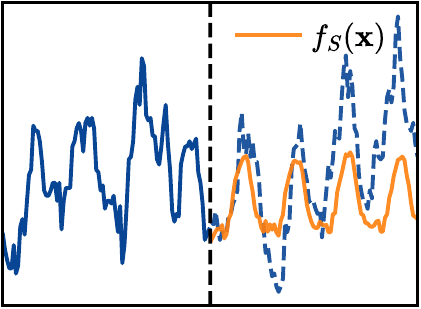}
        \caption{source model zero-shot prediction}
        \label{fig:zeroshot}
    \end{subfigure}

\caption{Feasibility and limitations of SFDA in TSF. The black dashed line separates the accessible target input $\mathbf{x}$ from the inaccessible target label $\mathbf{y}$. 
(a) We split $\mathbf{x}$ into history $\mathbf{x}^{(1)}$ and future $\mathbf{x}^{(2)}$ to train a target self-supervised model $g_T$. 
(b) $g_T$ generates reliable short-horizon pseudo labels $g_T(\mathbf{x}^{(2)})$. 
(c) Rolling $g_T$ for long-horizon prediction, e.g., $g_T(g_T(\mathbf{x}^{(2)}))$, suffers from error accumulation and cannot provide effective supervision. 
(d) The long-horizon source model prediction $f_S(\mathbf{x})$ is inaccurate under distribution shift.}
    \label{fig:self-supervised}
\end{figure*}

To bridge this gap, we identify the key characteristics and challenges of SFDA in TSF, as shown in Fig.~\ref{fig:self-supervised}: 1) In TSF, the input sequences and their prediction labels correspond to the same physical signal at different timestamps. This enables splitting the target input $\mathbf{x}$ into two temporal segments $\mathbf{x}^{(1)}$ and $\mathbf{x}^{(2)}$ to construct a self-supervised learning task (Fig.~\ref{fig:train}), from which an accurate \emph{short-term} forecasting model $g_T$ can be trained. Crucially, since $g_T$ is trained entirely from target input, it does not suffer from distribution shift and can therefore provide high-quality pseudo-labels for the early part of the target sequence (Fig.~\ref{fig:onestep}) to guide source model $f_S$ adaptation. 2) However, such guidance is inherently \emph{local} rather than \emph{global}: due to error accumulation, $g_T$ cannot perform accurate long-horizon forecasting in the later part of the target sequence (Fig.~\ref{fig:twostep} and~\ref{fig:sea_motivation}a), and therefore fails to provide effective supervision for long-horizon $f_S$ adaptation. 

On the other hand, $f_S$ performs long-horizon forecasting, but it is also inaccurate due to distribution shifts (Fig.~\ref{fig:zeroshot}). 
This raises a fundamental question: \textbf{how can reliable short-horizon supervision be leveraged to facilitate long-horizon source model adaptation?} A key challenge is that short- and long-horizon sequences differ in length, making direct temporal alignment infeasible. However, in the frequency domain, both sequences share the same underlying spectral components but at different resolutions: the energy concentrated at a single frequency in a short sequence is resolved into multiple neighboring frequencies in the longer one. This provides a natural basis for establishing cross-horizon correspondence. We therefore introduce Spectral Energy Allocation (SEA) pattern to formalize this process by jointly modeling energy allocation coefficients and inter-frequency distances. Moreover, we empirically show the consistency of SEA patterns within target sequences, indicating that they capture domain-specific spectral characteristics. We are therefore motivated to correct $\mathbf{SEA}(g_T(\mathbf{x}^{(2)}),f_S(\mathbf{x}))$, aligning it with $\mathbf{SEA}(\mathbf{x}^{(1)},\mathbf{x})$, thereby enabling global supervision for source model adaptation with short-horizon guidance. Our contributions can be summarized as:

(1) We characterize both feasibility and intrinsic limitations of SFDA in TSF, showing that target-only self-supervision provides reliable but inherently local guidance due to error accumulation.

(2) We introduce the notion of SEA pattern, which characterizes the spectral correspondence between a short-long signal pair rather than describing the property of a single signal. This allows long-horizon source model adaptation via short-horizon supervision. To the best of our knowledge, this is the first work exploring SFDA in TSF.

(3) We perform extensive experiments in diverse domain adaptation settings and validate our method consistently outperforms 13 existing SFDA and unsupervised domain adaptation baselines.

\section{Related Work}
\textbf{Unsupervised Domain Adaptation in TSF.}
Most existing UDA methods for time series data are developed for time series classification, including adversarial adaptation methods such as DANN~\cite{ganin2016domain}, VRADA~\cite{purushotham2017variational}, CoDATS~\cite{wilson2020multi}, SASA~\cite{cai2021time}, AdvSKM~\cite{liu2021adversarial}, CLUDA~\cite{ozyurt2022contrastive}, recent temporal-frequency methods such as RAINCOAT~\cite{he2023domain}, ACON~\cite{liu2024boosting}, and EDEN~\cite{liubreakthrough}, as well as pseudo-labeling and causal-disentanglement methods such as TransPL~\cite{kim2025transpl} and CauDiTS~\cite{sun2024caudits}. 
In contrast, UDA for TSF has received less attention, despite its practical importance in real-world forecasting scenarios. 
Representative works include AdaRNN~\cite{du2021adarnn}, which addresses temporal covariate shift to improve forecasting under distribution shift, DAF~\cite{jin2022domain}, which shares attention across domains to transfer knowledge, and GCA~\cite{li2023transferable}, which assumes stable causal structures across domains. 
However, these methods require access to source data, which is often impractical in privacy-sensitive applications.

\textbf{Source-Free Domain Adaptation in Classification.} 
Existing SFDA methods can be grouped into two categories: 1) generation-based approaches that synthesize source-like samples from the source model during adaptation~\cite{xia2021adaptive,yang2021generalized,yang2022attracting,zhang2023class,litrico2023guiding}. 2) pseudo-label correction-based approaches that progressively refine the pseudo-label~\cite{liang2020we,li2025learning,yang2021exploiting,karim2023c,su2025dica}. Representative classification-oriented SFDA methods include $\text{SF(DA)}^2$~\cite{hwang2024sfda2}, ProDe~\cite{tang2024proxy}, and DUET~\cite{lee2025duet}, which rely on augmentation, proxy-based adaptation, or decision-boundary regularization to improve target adaptation.
Recently, SFDA has been explored for time series classification, including LEMON~\cite{zhong2025source},
MAPU~\cite{ragab2023source},
E-MAPU~\cite{ragab2025evidentially}, and
TERSE~\cite{gong2025temporal}. 
Despite their effectiveness, these methods rely on clustering structure in the feature space to facilitate pseudo-labeling. However, such assumptions no longer holds in forecasting.

\textbf{Frequency-Domain Perspective in Time Series.} Existing frequency-domain forecasting methods exploit the spectrum of individual signals for representation learning, filtering, normalization, or frequency-bias mitigation~\cite{zhou2022fedformer,zhou2022film,xu2023fits,fan2024deep,piao2024fredformer,ye2024frequency}. However, directly aligning spectra does not resolve SFDA in TSF, since target forecasting labels are unavailable. In contrast, our proposed Spectral Energy Allocation (SEA) is not a spectrum-alignment objective: it does not describe the spectrum of a single signal, but characterizes the cross-resolution energy allocation relationship within a short-long signal pair. This pairwise formulation enables reliable short-horizon pseudo labels to guide long-horizon source-model adaptation, and constitutes one of the core contributions of this work. More importantly, SEA provides a label-free structural reference from accessible target input, making frequency-domain guidance feasible under the SFDA setting.

\section{Methodology}

In this section, we first present a self-supervised training strategy to provide reliable short-horizon supervision.
However, such supervision is insufficient for long-horizon source model adaptation. Therefore, we further introduce Spectral Energy Allocation (SEA) pattern alignment.
For simplicity, we assume the look-back window and the forecasting horizon are both $L$ so that $f_S(\cdot;\theta_S):\ \mathbb{R}^{L }\rightarrow\mathbb{R}^{L }$. We further show that our method naturally extends to general cases in the Appendix~\ref{apx:general-case}.
\subsection{Problem Formulation}

\paragraph{Time Series Forecasting.}
Given a historical time series $\mathbf{x} = \{ x_1, \ldots, x_L \} \in \mathbb{R}^{L \times C}$, where $L$ is the lookback window length and $C$ is the number of channels. The goal of Time Series Forecasting is to learn a model $f: \mathbb{R}^{L \times C}\rightarrow\mathbb{R}^{H \times C}$ that predicts the future $H$ time steps $\mathbf{\hat{y}} = \{ \hat{x}_{L+1}, \ldots, \hat{x}_{L+H} \} \in \mathbb{R}^{H \times C}$ approximating the ground truth $\mathbf{y} = \{ x_{L+1}, \ldots, x_{L+H} \} \in \mathbb{R}^{H \times C}$. We denote $\mathbf{x}_{i:j}=\{x_i,x_{i+1},\ldots, x_j\}$ as a slice of $\mathbf{x}$. For notation simplicity, we focus on the univariate case ($C=1, \mathbf{x}\in \mathbb{R}^L$). For multivariate data, the loss is computed per channel and averaged.

\paragraph{Source-Free Domain Adaptation in Time Series Forecasting.}
Under SFDA, we are given a \textit{source forecasting model} $f_S$ pre-trained on a \textit{labeled source dataset} $\mathcal{D}_{S} \triangleq \{ (\mathbf{x}_{i},\, \mathbf{y}_{i}) \}_{i=1}^{N_{S}}$, along with an \textit{unlabeled target dataset} $\mathcal{D}_{T} \triangleq \{ \mathbf{x}_j\}_{j=1}^{N_{T}}$. Our goal is to obtain a \textit{target forecasting model} $f_T$ that performs well on $\mathcal{D}_{T}$ by adapting $f_S$ to $\mathcal{D}_T$ without access to $\mathcal{D}_{S}$ or target labels. For brevity, we denote an example in $\mathcal{D}_T$ as $\mathbf{x}$ when no ambiguity arises.
\subsection{Self-Supervised Forecasting in the Target Domain}
\label{section1}

\textbf{Target Sequence Segmentation.} In TSF, input sequences and forecasting targets correspond to the same underlying physical signal at different timestamps. Motivated by this property, for each unlabeled target example $\mathbf{x} = \{x_1, x_2, \dots, x_L\} \in \mathcal{D}_T$, we split it into two ordered segments $\mathbf{x}^{(1)} = \mathbf{x}_{1:L_1}\in \mathbb{R}^{L_1}$ and $\mathbf{x}^{(2)} = \mathbf{x}_{L_1+1:L}\in \mathbb{R}^{L2}$, where $L_1+L_2=L$ and $k = L_1/L \in (0,1)$ is the segmentation ratio controlling the relative lengths of the two segments. Applying this operation to all target examples reorganizes the original unlabeled dataset $\mathcal{D}_T = \{\mathbf{x}_i\}_{i=1}^{N_{T}}$ into:
\begin{equation}
    \tilde{\mathcal{D}}_T = \{(\mathbf{x}^{(1)}_i, \mathbf{x}^{(2)}_i)\}_{i=1}^{N_{T}}.
\end{equation}

\textbf{Self-Supervised Model Training.}
Given $\tilde{\mathcal{D}}_T$, we construct a self-supervised learning task in the target domain. Specifically, for each pair $(\mathbf{x}^{(1)}, \mathbf{x}^{(2)}) \in \tilde{\mathcal{D}}_T$, the first segment $\mathbf{x}^{(1)}$ is treated as the input sequence, while the second segment $\mathbf{x}^{(2)}$ serves as its corresponding label. This naturally defines a short-term forecasting task, from which we train an auxiliary forecasting model $g_T(\cdot;\phi_T): \mathbb{R}^{L_1} \rightarrow \mathbb{R}^{L_2}$ in the target domain by solving:
\begin{equation}
\min_{\phi_T} \ \mathbb{E}_{(\mathbf{x}^{(1)}, \mathbf{x}^{(2)}) \sim \tilde{\mathcal{D}}_T} 
\Big[ \mathrm{MSE}\big( g_T(\mathbf{x}^{(1)};\phi_T), \ \mathbf{x}^{(2)} \big) \Big],
\end{equation}
where $\phi_T$ denotes the learnable parameters of $g_T$, and $\mathrm{MSE}(\cdot,\cdot)$ is the Mean Squared Error loss~\cite{lecun2015deep}. We term $g_T$ a \emph{self-supervised model} since its training labels $\mathbf{x}^{(2)}$ are obtained by manually segmenting the unlabeled target sequences $\mathcal{D}_T$.

\textbf{Pseudo Labels from Self-Supervised Model.}
As $g_T$ is trained entirely on the target domain,
it can provide reliable pseudo labels without being affected by the source-target distribution shift.
For each unlabeled target example $\mathbf{x}\in\mathcal{D}_T$, we extract its most recent segment of length $L_1$ as input:
\begin{equation}
\mathbf{x}^{\mathrm{in}}=\mathbf{x}_{L-L_1+1:L}\in\mathbb{R}^{L_1},
\qquad
\hat{\mathbf{y}}^{g}=g_T(\mathbf{x}^{\mathrm{in}};\phi_T)\in\mathbb{R}^{L_2},
\end{equation}
where $\hat{\mathbf{y}}^{g}$ is the pseudo label produced by $g_T$.
The segmentation ratio $k$ determines the input and output lengths through $k=L_1/L$ and $L_2=L-L_1$, and therefore controls the trade-off between pseudo-label horizon and accuracy.
A smaller $k$ yields a longer pseudo-label horizon but makes the forecasting task harder, while a larger $k$ improves pseudo-label accuracy but shortens the available supervision horizon.
To achieve a favorable trade-off, we fix $k=0.5$ (i.e., $L_1=L_2=L/2$) across all experiments without any tuning, which eliminates the need to tune this hyperparameter in realistic SFDA scenarios where target-domain validation labels are unavailable. The empirical effect of $k$ is reported in Fig.~\ref{fig:sensitivity_case}(b), which supports the effectiveness of this default choice. 

Note that $f_S$ performs long-horizon forecasting with output length $L$, whereas the pseudo label $\hat{\mathbf{y}}^{g}$ from $g_T$ has length only $L/2 < L$, leading to a horizon mismatch.
A naive idea is to recursively apply $g_T$ twice in a rolling manner to obtain a length-$L$ pseudo label.
However, such a rolling strategy is unreliable because prediction errors accumulate over rolling times. The empirical evidence is provided in Fig.~\ref{fig:sea_motivation}a, where the second-half pseudo-label MSE is consistently larger than that of first-half across 4 datasets. Here, the first-half and second-half pseudo-labels are obtained by applying $g_T$ once and twice respectively, yielding $g_T(\mathbf{x}^{\mathrm{in}})$ and $g_T(g_T(\mathbf{x}^{\mathrm{in}}))$. This error accumulation phenomenon
indicates that we can only trust $\hat{\mathbf{y}}^{g}$ as \emph{local guidance} to supervises the first half of $\hat{\mathbf{y}}^{f}$, resulting in the \textbf{S}elf-\textbf{S}upervised \textbf{M}odel \textbf{P}seudo-\textbf{L}abel Loss \textbf{(SSM-PL)}:
\begin{equation}
\mathcal{L}_{\text{SSM-PL}}
=
\mathrm{MSE}\!\left(\hat{\mathbf{y}}^{f}_{1:L/2},\,\hat{\mathbf{y}}^{g}\right),
\end{equation}
where $\hat{\mathbf{y}}^{f}=f_S(\mathbf{x};\theta_S)\in\mathbb{R}^{L}$ is the long-horizon prediction from the source model.
\subsection{Spectral Energy Allocation Pattern Alignment}
\label{sec:sea}
\begin{figure}[t]
    \centering
    \includegraphics[width=\linewidth]{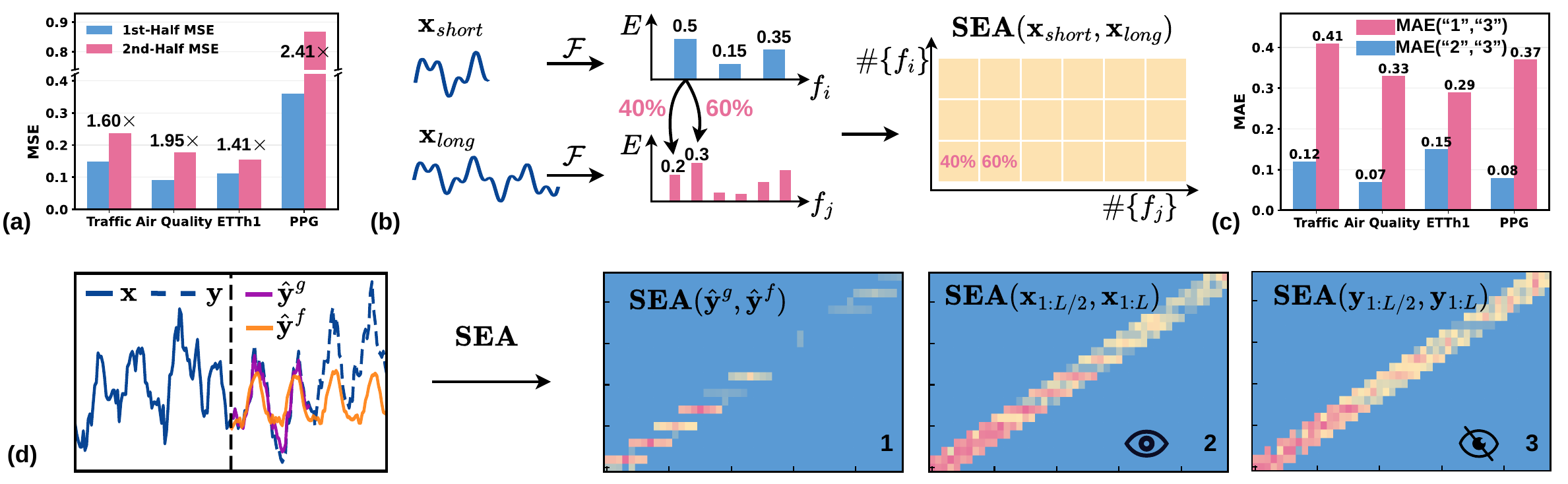}
\caption{
    \textbf{(a) Error accumulation.}
    The first-half MSE is measured from $g_T(\mathbf{x}^{(2)})$, while the second-half MSE is measured from the rolling prediction $g_T(g_T(\mathbf{x}^{(2)}))$.
    \textbf{(b) Definition of spectral energy allocation.}
    SEA models how energy from one short-sequence frequency bin is allocated to multiple neighboring long-sequence frequency bins.
    \textbf{(c, d) SEA consistency.}
    Quantitative and visual comparisons under the ETTh2$\to$ETTh1 setting show that the input-induced SEA is consistent within the label-induced SEA, motivating us to recover the inaccessible label property from accessible target input. More visualizations are shown in Appendix~\ref{apx:sea_visualization}.
}
\label{fig:sea_motivation}
\end{figure}
\textbf{Spectral Energy Allocation (SEA) Pattern.} \emph{To leverage the reliable short-horizon supervision provided by $g_T$ to facilitate long-horizon source model adaptation}, we seek a structural correspondence between short and long horizons that can bridge local guidance and long-range forecasting. 
Specifically, consider two time series with different horizons sampled from the same underlying physical signal at the same sampling rate: a short-horizon sequence $\mathbf{x}_{1:L_s}=\{x_1, x_2, \dots, x_{L_s}\} \in \mathbb{R}^{L_s}$ and a long-horizon sequence $\mathbf{x}_{1:L_l}=\{x_1, x_2, \dots, x_{L_l}\}\in \mathbb{R}^{L_l}$, where $L_l > L_s$. We apply the real Fourier transform (rFFT) along the temporal dimension.
For a time series $\mathbf{x}_{1:L} \in \mathbb{R}^{L}$, the rFFT produces a frequency-domain representation:
\begin{equation}
\begin{aligned}
\mathbf{X} &= \mathrm{rFFT}(\mathbf{x}_{1:L})=[X_1,X_2,\dots,X_{L_f}] \in \mathbb{C}^{L_f},
   \quad L_f = L/2 + 1, \\
f_k &= k/L \in \left[0, \tfrac{1}{2}\right],
   \quad k = 0, 1, \dots, L/2
\end{aligned}
\label{eq:rfft}
\end{equation}
The corresponding frequency resolution is defined as the spacing between adjacent bins:
\begin{equation}
\Delta f = f_{k+1} - f_k = 1/L
\end{equation}
This shows that the long sequence admits a denser normalized-frequency grid over $[0,0.5]$, so that energy concentrated at a single short-sequence frequency will be dispersed across multiple neighboring long-sequence frequencies, as illustrated in Fig.~\ref{fig:sea_motivation}b.
This observation raises a natural question:
\textit{Can we model the above ``spectral energy allocation'' process to bridge the short-horizon pseudo-labels from $g_T$ and the long-horizon predictions of $f_S$?}

To answer it, we define the \textbf{S}pectral \textbf{E}nergy \textbf{A}llocation (SEA) pattern progressively as follows. We first compute the normalized spectral energy at each frequency $f_k$:
\begin{equation}
\begin{aligned}
E(f_k) 
= |X_k|^2 
 ,\quad 
\bar {E}(f_k)
=
E_k\,/\, \sum_{u=0}^{L_f-1} E(f_u)
\end{aligned}
\end{equation}%
Given a short sequence $\mathbf{x}_{1:L_s}$ and a longer one $\mathbf{x}_{1:L_l}$, their frequencies are $f_i^{(s)}=i/L_s$ and $f_j^{(l)}=j/L_l$ according to Eq.~\ref{eq:rfft}.
The SEA pattern is defined as a matrix whose elements are the energy allocation coefficients between short--long frequency pairs $(f_i^{(s)}, f_j^{(l)})$:
\begin{align}
&\mathbf{SEA}(\mathbf{x}_{1:L_s},\, \mathbf{x}_{1:L_l})
\in
\mathbb{R}^{\,L_f^{(s)} \times L_f^{(l)}} \\
&[\mathbf{SEA}(\mathbf{x}_{1:L_s},\, \mathbf{x}_{1:L_l})]_{(i,j)}
=
\bar{E}^{(l)}(f_j^{(l)})
\,/\,
\bar{E}^{(s)}(f_i^{(s)}) \nonumber
\end{align}%
Considering energy is more likely to be allocated to neighboring frequency than distant ones~\cite{oppenheim1997signals},  
we introduce a Gaussian kernel weight with bandwidth $\sigma=1/L$ matching the long-horizon frequency resolution, which gives more weight to close frequency, the effect of $\sigma$ is shown in Appendix~\ref{apx:sigma}:
\begin{align}
\label{eq:weight}
    &w(i,j)=
\exp (
-| f_i^{(s)} - f_j^{(l)} |^2 /2\sigma^2
)\\
&[\mathbf{SEA}(\mathbf{x}_{1:L_s}, \mathbf{x}_{1:L_l})]_{(i,j)} \nonumber
=
w(i,j)*
\bar{E}^{(l)}\!(f_j^{(l)})
\! / \!
\bar{E}^{(s)}\!(f_i^{(s)})
\end{align}
The SEA pattern thus defines the mapping:
\begin{equation}
\mathbf{SEA}: 
\mathbb{R}^{L_s} \times \mathbb{R}^{L_l}
\longrightarrow
\mathbb{R}^{(L_s/2+1) \times (L_l/2+1)}.
\end{equation}
Therefore, we could use the SEA pattern matrix to represent the spectral correspondence between a short time series and a longer one. 

\textbf{SEA Pattern Alignment.}
Building on the above formulation, we further investigate the properties of SEA patterns. 
Specifically, we construct and compare three types of SEA patterns:
\begin{enumerate}[
    label=\circnum{\arabic*},
    leftmargin=1.7em,
    itemsep=0.15em,
    topsep=0.2em
]
    \item \emph{Pseudo label-induced SEA}. Computed from the short-horizon prediction of the self-supervised model $g_T$ and the long-horizon prediction of the source model $f_S$, i.e., $\mathbf{SEA}(\hat{\mathbf{y}}^{g}, \hat{\mathbf{y}}^{f})$.
    
    \item \emph{input-induced SEA}. Computed from the accessible target input sequence utilizing temporal segmentation, i.e., $\mathbf{SEA}(\mathbf{x}_{1:L/2}, \mathbf{x})$.
    
    \item \emph{label-induced SEA}. Computed from the true target future sequence, i.e., $\mathbf{SEA}(\mathbf{y}_{1:L/2}, \mathbf{y})$, which is inaccessible during adaptation.
\end{enumerate}

Critically, Fig.~\ref{fig:sea_motivation}(d) provides a qualitative comparison among the three SEA patterns. 
We observe that the input-induced SEA, $\mathbf{SEA}(\mathbf{x}_{1:L/2}, \mathbf{x})$, is highly similar to the label-induced SEA, $\mathbf{SEA}(\mathbf{y}_{1:L/2}, \mathbf{y})$, while the pseudo label-induced SEA, $\mathbf{SEA}(\hat{\mathbf{y}}^{g}, \hat{\mathbf{y}}^{f})$, shows a clear deviation from both of them. 
To further quantify this observation, we compare two MAE distances across four benchmarks in Fig.~\ref{fig:sea_motivation}c: 
$\mathrm{MAE}(\mathbf{SEA}(\hat{\mathbf{y}}^{g}, \hat{\mathbf{y}}^{f}), \mathbf{SEA}(\mathbf{y}_{1:L/2}, \mathbf{y}))$ and 
$\mathrm{MAE}(\mathbf{SEA}(\mathbf{x}_{1:L/2}, \mathbf{x}), \mathbf{SEA}(\mathbf{y}_{1:L/2}, \mathbf{y}))$. 
The results show that the input-induced SEA is much closer to the inaccessible label-induced SEA than the pseudo label-induced SEA.

The above experimental observations indicate that the SEA pattern captures domain-specific spectral characteristics and exhibits strong consistency within the same physical signal. This consistency can be leveraged to correct the long-horizon pseudo-labels generated by the source model, using both the target input and the shift-free short-horizon prediction. Specifically, the accessible input-induced SEA serves as a proxy for the inaccessible label-induced SEA, allowing us to adapt $f_S$ by aligning the pseudo label-induced SEA with the input-induced SEA as follows:
\begin{equation}
\mathcal{L}_{\mathrm{SEA}}
=
\mathrm{MAE}(
\mathbf{SEA}(\hat{\mathbf{y}}^{g},\, \hat{\mathbf{y}}^{f}),\,
\mathbf{SEA}(\mathbf{x}^{(1)},\, \mathbf{x})
).
\label{eq:avg-sea}
\end{equation}
By minimizing this loss, we leverage the structured correspondence that the SEA pattern establishes across temporal horizons, enabling effective long-horizon source model adaptation.

\textbf{Overall Adaptation Objective.}
Algorithm~\ref{alg:method} summarizes our two-stage adaptation pipeline. 
In Stage 1, we train a target self-supervised model $g_T$ by manually segmenting the unlabeled target sequences, which has the capability to provide reliable short-horizon pseudo labels. 
In Stage 2, $g_T$ is fixed and we adapt the source-pretrained model $f_S$ by combining temporal pseudo-label supervision with SEA pattern alignment as follows:  
\begin{equation}
    \mathcal{L}
    =
    \lambda \mathcal{L}_{\mathrm{SSM-PL}}
    +
    (1-\lambda) \mathcal{L}_{\mathrm{SEA}},
\end{equation}
Here, $\mathcal{L}_{\mathrm{SSM-PL}}$ provides direct temporal supervision and thus preserves phase information while $ \mathcal{L}_{\mathrm{SEA}}$ provides spectral-energy supervision. This complementarity is supported by the ablation study in Table.~\ref{tab:ablation}. The balance weight $\lambda$ between the two objectives is a hyperparameter whose effect is further studied in Sec.~\ref{sec.exp.ablation}, as shown in Fig.~\ref{fig:sensitivity_case}(a).
\begin{algorithm}[t]
\caption{Overall Adaptation Algorithm}
\label{alg:method}
\renewcommand{\algorithmicrequire}{\textbf{Input:}}
\renewcommand{\algorithmicensure}{\textbf{Output:}}
\begin{algorithmic}[1]
\REQUIRE Source-pretrained model $f_S(\cdot;\theta_S)$; randomly initialized self-supervised model $g_T(\cdot;\phi_T)$; unlabeled target dataset $\mathcal{D}_T = \{\mathbf{x}_i\}_{i=1}^{N_T} \subset \mathbb{R}^{L}$.
\renewcommand{\algorithmicensure}{\textbf{Parameter:}}
\ENSURE Balancing weight $\lambda$; segmentation ratio $k = 0.5$.
\renewcommand{\algorithmicensure}{\textbf{Output:}}
\ENSURE Adapted source model parameters $\theta_S^{*}$.

\STATE \textcolor{algocomment}{\textit{/* Stage 1: Self-supervised training of $g_T$ on the target domain */}}
\STATE Build $\tilde{\mathcal{D}}_T$ from $\mathcal{D}_T$ by splitting each $\mathbf{x}_i$ into $\mathbf{x}^{(1)}_i$ and $\mathbf{x}^{(2)}_i$ \hfill \textcolor{algocomment}{$\triangleright$ segmentation by ratio $k$}
\FOR{each minibatch from $\tilde{\mathcal{D}}_T$ until convergence}
    \STATE $\phi_T \leftarrow \arg\min_{\phi_T}\ \mathbb{E}_{(\mathbf{x}_i^{(1)}, \mathbf{x}_i^{(2)}) \sim \tilde{\mathcal{D}}_T} \bigl[\, \mathrm{MSE}\bigl(g_T(\mathbf{x}_i^{(1)};\phi_T),\, \mathbf{x}_i^{(2)}\bigr) \bigr]$
\ENDFOR

\STATE \textcolor{algocomment}{\textit{/* Stage 2: Source model adaptation via SSM-PL and SEA alignment */}}
\FOR{each minibatch $\mathbf{x} \sim \mathcal{D}_T$ until convergence}
    \STATE $\hat{\mathbf{y}}^{f} = f_S(\mathbf{x};\theta_S) \in \mathbb{R}^{L}$ \hfill \textcolor{algocomment}{$\triangleright$ unreliable long-horizon prediction from $f_S$}
    \STATE $\mathbf{x}^{\mathrm{in}} = \mathbf{x}_{L/2+1:L},\quad \hat{\mathbf{y}}^{g} = g_T(\mathbf{x}^{\mathrm{in}};\phi_T) \in \mathbb{R}^{L/2}$ \hfill \textcolor{algocomment}{$\triangleright$ reliable short-horizon pseudo label}

    \STATE $\begin{aligned}
    \mathcal{L}_{\mathrm{SSM\text{-}PL}} 
    &= \mathrm{MSE}\bigl(\hat{\mathbf{y}}^{f}_{1:L/2},\, \hat{\mathbf{y}}^{g}\bigr), \quad
    \mathcal{L}_{\mathrm{SEA}} 
    = \mathrm{MAE}\bigl(\mathbf{SEA}(\hat{\mathbf{y}}^{g},\, \hat{\mathbf{y}}^{f}),\ \mathbf{SEA}(\mathbf{x}_{1:L/2},\, \mathbf{x})\bigr).
    \end{aligned}$

\STATE $\theta_S \leftarrow \arg\min_{\theta_S}\ 
\lambda\, \mathcal{L}_{\mathrm{SSM\text{-}PL}} 
+ (1-\lambda)\, \mathcal{L}_{\mathrm{SEA}}$,  $\quad\theta_S^{*} \leftarrow \theta_S$
\hfill \textcolor{algocomment}{$\triangleright$ update source model}
\ENDFOR
\end{algorithmic}
\end{algorithm}

\begin{table*}[t!]
\captionsetup{font=normalsize}
\setlength{\heavyrulewidth}{1.5pt}
\centering
\caption{Cross-domain evaluation MSE and MAE on Air Quality and PPG-DaLiA datasets.
We use iTransformer as our primary forecasting backbone, experiment across more backbones is in Tab~\ref{tab:backbone}.}
\label{tab:comparison1}
\setlength{\tabcolsep}{3.5pt}
\renewcommand{\arraystretch}{1.15}
\resizebox{\textwidth}{!}{%
\begin{tabular}{cllcccccccccccccccc}
\toprule

\multirow{3}{*}{} & \multirow{3}{*}{Methods} & \multirow{3}{*}{Venue}
& \multicolumn{8}{c}{Air Quality}
& \multicolumn{8}{c}{PPG-DaLiA} \\
\cmidrule(lr){4-11}\cmidrule(lr){12-19}

& & & \multicolumn{2}{c}{B$\rightarrow$S} & \multicolumn{2}{c}{T$\rightarrow$B}
  & \multicolumn{2}{c}{G$\rightarrow$T} & \multicolumn{2}{c}{S$\rightarrow$G}
  & \multicolumn{2}{c}{S1$\rightarrow$S2} & \multicolumn{2}{c}{S3$\rightarrow$S6}
  & \multicolumn{2}{c}{S5$\rightarrow$S10} & \multicolumn{2}{c}{S14$\rightarrow$S4} \\

& & & MSE & MAE & MSE & MAE
  & MSE & MAE & MSE & MAE
  & MSE & MAE & MSE & MAE
  & MSE & MAE & MSE & MAE \\
\midrule

\multirow{1}{*}{} & Source Only & --
& 0.875 & 0.804  & 0.893 & 0.681
& 0.762 & 0.630 & 0.632 & 0.559
& 0.484 & 0.487 & 0.218 & 0.324
& 0.217 & 0.328 & 0.527 & 0.576  \\
\midrule

\multirow{8}{*}{\rotatebox{90}{UDA-TSF}} 
& DANN-RNN & JMLR16
& 0.716 & 0.577 & 0.886 & 0.615
& 0.733 & 0.568 & 0.571 & 0.503
& 0.449 & 0.459 & 0.201 & 0.311
& 0.175 & 0.295 & 0.516 & 0.570 \\

& AdaRNN & CIKM21
& 0.719 & 0.578 & 0.875 & 0.612
& 0.698 & 0.554 & 0.550 & 0.499
& 0.394 & 0.430 & 0.197 & 0.308
& 0.164 & 0.285 & 0.498 & 0.517 \\

& DAF & ICML22
& \secondcell{0.705} & \secondcell{0.564} & 0.879 & 0.614
& 0.671 & \secondcell{0.543} & 0.541 & 0.495
& 0.370 & \secondcell{0.413} & \secondcell{0.177} & \secondcell{0.292}
& \secondcell{0.156} & \secondcell{0.279} & 0.501 & 0.521 \\

& RAINCOAT & ICML23
& 0.776 & 0.579 & 0.891 & 0.651
& 0.742 & 0.572 & 0.595 & 0.534
& 0.468 & 0.469 & 0.213 & 0.322
& 0.190 & 0.311 & 0.513 & 0.568 \\

& CauDiTS & ICML24
& 0.726 & 0.573 & \secondcell{0.874} & \secondcell{0.611}
& 0.698 & 0.553 & \secondcell{0.539} & \secondcell{0.491}
& 0.382 & 0.425 & 0.186 & 0.302
& 0.162 & 0.286 & \secondcell{0.496} & \secondcell{0.516} \\

& ACON & NeurIPS24
& 0.779 & 0.678 & 0.892 & 0.618
& 0.740 & 0.581 & 0.594 & 0.511
& 0.476 & 0.472 & 0.211 & 0.319
& 0.187 & 0.305 & 0.519 & 0.572 \\

& TransPL & ICML25
& 0.722 & 0.581 & 0.883 & 0.628
& 0.696 & 0.546 & 0.568 & 0.508
& 0.387 & 0.419 & 0.193 & 0.296
& 0.169 & 0.287 & 0.511 & 0.554 \\

& EDEN & NeurIPS25
& 0.713 & 0.571 & 0.885 & 0.616
& 0.725 & 0.565 & 0.566 & 0.501
& 0.465 & 0.467 & 0.209 & 0.318
& 0.183 & 0.302 & 0.509 & 0.566 \\
\midrule

\multirow{6}{*}{\rotatebox{90}{SFDA}} 
& MAPU & KDD23
& 0.823 & 0.795 & 0.891 & 0.621
& 0.753 & 0.599 & 0.607 & 0.521
& 0.479 & 0.475 & 0.213 & 0.320
& 0.205 & 0.331 & 0.516 & 0.570 \\

& $\text{SF(DA)}^2$ & ICLR24
& 0.749 & 0.635 & 0.884 & 0.617
& 0.689 & 0.549 & 0.578 & 0.509
& 0.452 & 0.461 & 0.210 & 0.319
& 0.193 & 0.318 & 0.507 & 0.565 \\

& TERSE & KDD25
& 0.795 & 0.686 & 0.889 & 0.613
& 0.713 & 0.562 & 0.584 & 0.510
& 0.459 & 0.466 & 0.203 & 0.316
& 0.206 & 0.335 & 0.507 & 0.565 \\

& ProDe & ICLR25
& 0.747 & 0.618 & 0.887 & 0.624
& \secondcell{0.662} & 0.544 & 0.573 & 0.507
& \secondcell{0.365} & 0.434 & 0.198 & 0.306
& 0.184 & 0.304 & 0.512 & 0.566 \\

& DUET & NeurIPS25
& 0.788 & 0.683 & 0.893 & 0.622
& 0.728 & 0.568 & 0.594 & 0.519
& 0.465 & 0.456 & 0.204 & 0.314
& 0.198 & 0.312 & 0.518 & 0.564 \\

& \textbf{Ours} & --
& \bestcell{0.686} & \bestcell{0.559} & \bestcell{0.872} & \bestcell{0.604}
& \bestcell{0.645} & \bestcell{0.532} & \bestcell{0.523} & \bestcell{0.465}
& \bestcell{0.361} & \bestcell{0.396} & \bestcell{0.145} & \bestcell{0.228}
& \bestcell{0.135} & \bestcell{0.261} & \bestcell{0.481} & \bestcell{0.493} \\

\bottomrule
\end{tabular}%
}

\vspace{0.25em}
\begin{minipage}{\textwidth}
\scriptsize
\emph{Note:} Lower is better. Darker and lighter blue backgrounds denote the best and second-best results, respectively.
\end{minipage}

\end{table*}

\begin{table*}[t!]
\captionsetup{font=normalsize}
\setlength{\heavyrulewidth}{1.5pt}
\centering
\caption{Cross-domain evaluation MSE and MAE on Bay Area Traffic and ETT datasets.
For ETT, H1/H2 denote ETTh1/ETTh2, and M1/M2 denote ETTm1/ETTm2.}
\label{tab:comparison2}
\setlength{\tabcolsep}{3.5pt}
\renewcommand{\arraystretch}{1.15}
\resizebox{\textwidth}{!}{%
\begin{tabular}{cllcccccccccccccccc}
\toprule

\multirow{3}{*}{} & \multirow{3}{*}{Methods} & \multirow{3}{*}{Venue}
& \multicolumn{8}{c}{Bay Area Traffic}
& \multicolumn{8}{c}{ETT} \\
\cmidrule(lr){4-11}\cmidrule(lr){12-19}

& & & \multicolumn{2}{c}{Spr.$\to$Aut.} & \multicolumn{2}{c}{Sum.$\to$Win.}
  & \multicolumn{2}{c}{Aut.$\to$Sum.} & \multicolumn{2}{c}{Win.$\to$Spr.}
  & \multicolumn{2}{c}{H1$\to$H2} & \multicolumn{2}{c}{H2$\to$H1}
  & \multicolumn{2}{c}{M1$\to$M2} & \multicolumn{2}{c}{M2$\to$M1} \\

& & & MSE & MAE & MSE & MAE
  & MSE & MAE & MSE & MAE
  & MSE & MAE & MSE & MAE
  & MSE & MAE & MSE & MAE \\
\midrule

\multirow{1}{*}{} & Source Only & --
& 0.455 & 0.425 & 0.670 & 0.521
& 0.661 & 0.537 & 0.479 & 0.465
& 0.361 & 0.401 & 0.578 & 0.518
& 0.224 & 0.312 & 0.616 & 0.493 \\
\midrule

\multirow{8}{*}{\rotatebox{90}{UDA-TSF}} 
& DANN-RNN & JMLR16
& 0.439 & 0.331 & 0.436 & 0.435
& 0.655 & 0.407 & 0.443 & 0.459
& 0.324 & 0.364 & 0.402 & 0.419
& 0.200 & 0.278 & 0.408 & 0.412 \\

& AdaRNN & CIKM21
& 0.424 & 0.326 & 0.421 & 0.441
& 0.650 & 0.415 & 0.439 & 0.458
& 0.319 & 0.361 & 0.397 & 0.411
& 0.199 & 0.278 & 0.389 & 0.408 \\

& DAF & ICML22
& 0.403 & 0.338 & \secondcell{0.416} & 0.428
& \secondcell{0.596} & 0.409 & 0.426 & 0.414
& \secondcell{0.314} & \secondcell{0.358} & 0.398 & 0.414
& \secondcell{0.195} & \secondcell{0.277} & 0.394 & 0.403 \\

& RAINCOAT & ICML23
& 0.448 & 0.371 & 0.509 & 0.464
& 0.653 & 0.412 & 0.469 & 0.473
& 0.340 & 0.377 & 0.443 & 0.447
& 0.217 & 0.293 & 0.536 & 0.465 \\

& CauDiTS & ICML24
& 0.412 & 0.336 & 0.417 & \secondcell{0.426}
& 0.607 & 0.409 & \secondcell{0.418} & \secondcell{0.384}
& 0.321 & 0.363 & 0.396 & 0.410
& 0.201 & 0.279 & 0.388 & 0.402 \\

& ACON & NeurIPS24
& 0.444 & 0.340 & 0.463 & 0.450
& 0.659 & 0.414 & 0.445 & 0.456
& 0.333 & 0.374 & 0.435 & 0.442
& 0.212 & 0.289 & 0.502 & 0.452 \\

& TransPL & ICML25
& 0.421 & 0.339 & 0.424 & 0.434
& 0.612 & 0.408 & 0.426 & 0.422
& 0.323 & 0.366 & 0.408 & 0.417
& 0.204 & 0.282 & 0.396 & 0.413 \\

& EDEN & NeurIPS25
& \secondcell{0.401} & \secondcell{0.326} & 0.420 & 0.433
& 0.605 & \secondcell{0.404} & 0.419 & 0.385
& 0.327 & 0.364 & 0.416 & 0.428
& 0.204 & 0.281 & 0.462 & 0.436 \\
\midrule

\multirow{6}{*}{\rotatebox{90}{SFDA}} 
& MAPU & KDD23
& 0.449 & 0.394 & 0.542 & 0.490
& 0.644 & 0.415 & 0.462 & 0.486
& 0.348 & 0.380 & 0.449 & 0.451
& 0.221 & 0.297 & 0.547 & 0.469 \\

& $\text{SF(DA)}^2$ & ICLR24
& 0.421 & 0.360 & 0.517 & 0.476
& 0.630 & 0.422 & 0.434 & 0.475
& 0.338 & 0.372 & 0.468 & 0.462
& 0.209 & 0.287 & 0.511 & 0.456 \\

& TERSE & KDD25
& 0.445 & 0.377 & 0.529 & 0.482
& 0.650 & 0.407 & 0.451 & 0.475 
& 0.350 & 0.381 & 0.457 & 0.457
& 0.211 & 0.296 & 0.527 & 0.450 \\

& ProDe & ICLR25
& 0.432 & 0.356 & 0.498 & 0.468
& 0.631 & 0.419 & 0.456 & 0.463
& 0.342 & 0.373 & \secondcell{0.394} & \secondcell{0.409}
& 0.213 & 0.294 & \secondcell{0.386} & \secondcell{0.401} \\

& DUET & NeurIPS25
& 0.441 & 0.371 & 0.531 & 0.479
& 0.637 & 0.421 & 0.467 & 0.472
& 0.346 & 0.379 & 0.458 & 0.443
& 0.216 & 0.295 & 0.493 & 0.439 \\

& \textbf{Ours} & --
& \bestcell{0.392} & \bestcell{0.325} & \bestcell{0.388} & \bestcell{0.374}
& \bestcell{0.571} & \bestcell{0.403} & \bestcell{0.411} & \bestcell{0.381}
& \bestcell{0.308} & \bestcell{0.357} & \bestcell{0.387} & \bestcell{0.405}
& \bestcell{0.189} & \bestcell{0.276} & \bestcell{0.381} & \bestcell{0.396} \\

\bottomrule
\end{tabular}%
}

\vspace{0.25em}
\begin{minipage}{\textwidth}
\scriptsize
\emph{Note:} Lower is better. Darker and lighter blue backgrounds denote the best and second-best results, respectively.
\end{minipage}

\end{table*}
\section{Experiments}

\subsection{Experiment Settings}
\label{sec:exp_setting}
\textbf{Datasets and Evaluation Metrics.}
To systematically investigate domain adaptation in time series forecasting, we conduct experiments on four real-world datasets: Air Quality~\cite{zheng2015forecasting}, PPGDaLiA~\cite{PpgDalia495}, Bay Area Traffic~\cite{lai2018modeling}, and ETT~\cite{zhou2021informer}. These datasets cover weather, medicine, traffic, and energy domains. To evaluate the performance of our methods, we employ two widely used evaluation metrics in time series forecasting tasks: Mean Absolute Error (MAE) and Mean Squared Error (MSE), detailed description is in appendix~\ref{apx:dataset_descriptions}. \textbf{More details are in appendix~\ref{app:implementation} and~\ref{apx:hyperparameter_selection}.}

\textbf{Domain Adaptation Settings.}  
(1) The Air Quality dataset contains recordings from four Chinese cities: Beijing (B), Tianjin (T), Guangzhou (G), and Shenzhen (S). We consider four adaptation scenarios: (i) B$\rightarrow$S, (ii) T$\rightarrow$B, (iii) G$\rightarrow$T, and (iv) S$\rightarrow$G. We set the forecasting horizon $L=24$ to predict air quality for the next 24 hours.  
(2) The PPG-DaLiA dataset contains physiological data from 15 subjects: S1$\rightarrow$S2 (male$\rightarrow$male), S3$\rightarrow$S6 (male$\rightarrow$female), S5$\rightarrow$S10 (female$\rightarrow$female), and S14$\rightarrow$S4 (female$\rightarrow$male). We set $L=300$ to predict heart rate for the next 300 seconds.  
(3) The Bay Area Traffic dataset records hourly road occupancy from 862 sensors on San Francisco Bay Area freeways. We consider seasonal domain shifts: (i) Spring$\rightarrow$Fall, (ii) Summer$\rightarrow$Winter, (iii) Fall$\rightarrow$Summer, and (iv) Winter$\rightarrow$Spring. We set $L=96$ to predict traffic conditions for the next 96 hours.  
(4) The ETT dataset contains power load features from two stations. We consider station-level adaptation: (i) ETTh1$\rightarrow$ETTh2, (ii) ETTh2$\rightarrow$ETTh1, (iii) ETTm1$\rightarrow$ETTm2, and (iv) ETTm2$\rightarrow$ETTm1. We set $L=96$ to predict Transformer Temperature for the next 96 timesteps.

\textbf{Baselines.} 
As an underexplored topic, SFDA for TSF lacks established baselines. We therefore compare with representative methods from two most-related adaptation settings. 
(1) Unsupervised Domain Adaptation (UDA) for time series, we adopt DAF~\cite{jin2022domain}, ACON~\cite{liu2024boosting}, DANN-RNN(DANN~\cite{ganin2016domain} with RNN backbones), AdaRNN~\cite{du2021adarnn}, EDEN~\cite{liubreakthrough}, RAINCOAT~\cite{he2023domain}, TransPL~\cite{kim2025transpl}, and CauDiTS~\cite{sun2024caudits}.  For
(2) SFDA for classification, we adopt MAPU~\cite{ragab2023source}, TERSE~\cite{gong2025temporal}, $\text{SF(DA)}^2$~\cite{hwang2024sfda2}, ProDe~\cite{tang2024proxy}, and DUET~\cite{lee2025duet}. 
To adapt these baselines to our TSF setting, we replace classification heads with forecasting heads when needed. Augmentation-based methods, such as $\text{SF(DA)}^2$, are directly applied to time series inputs.

\begin{table*}[t]
\centering
\caption{Adaptation evaluation with four different time series forecasting backbones.
The MSE results of source only $f_S$ and our adaptation method are reported. 
To save space, we use compact scenario abbreviations: S1 is abbreviated as 1 for PPG-DaLiA; S, U, A, W denote Spring, Summer, Autumn, and Winter in Bay Area Traffic; and the ETT prefix is omitted for the ETT dataset.}
\label{tab:backbone}
\scriptsize
\setlength{\tabcolsep}{3.0pt}
\renewcommand{\arraystretch}{1.05}
\resizebox{\textwidth}{!}{%
\begin{tabular}{llcccccccccccccccc}
\toprule
\multirow{2}{*}{Backbone} 
& \multirow{2}{*}{Method}
& \multicolumn{4}{c}{Air Quality}
& \multicolumn{4}{c}{PPG-DaLiA}
& \multicolumn{4}{c}{Bay Area Traffic}
& \multicolumn{4}{c}{ETT} \\
\cmidrule(lr){3-6}
\cmidrule(lr){7-10}
\cmidrule(lr){11-14}
\cmidrule(l){15-18}
& 
& B$\to$S & T$\to$B & G$\to$T & S$\to$G
& 1$\to$2 & 3$\to$6 & 5$\to$10 & 14$\to$4
& S$\to$A & U$\to$W & A$\to$U & W$\to$S
& H1$\to$H2 & H2$\to$H1 & M1$\to$M2 & M2$\to$M1 \\
\midrule

\multirow{2}{*}{iTransformer}
& $f_S$
& 0.875 & 0.893 & 0.762 & 0.632
& 0.484 & 0.218 & 0.217 & 0.527
& 0.455 & 0.670 & 0.661 & 0.479
& 0.361 & 0.578 & 0.224 & 0.616 \\
& Ours
& \bestcell{0.686} & \bestcell{0.872} & \bestcell{0.645} & \bestcell{0.523}
& \bestcell{0.361} & \bestcell{0.145} & \bestcell{0.135} & \bestcell{0.481}
& \bestcell{0.392} & \bestcell{0.388} & \bestcell{0.571} & \bestcell{0.411}
& \bestcell{0.308} & \bestcell{0.387} & \bestcell{0.189} & \bestcell{0.381} \\

\multirow{2}{*}{PatchTST}
& $f_S$
& 0.881 & 0.890 & 0.774 & 0.702
& 0.455 & 0.219 & 0.247 & 0.616
& 0.456 & 0.669 & 0.673 & 0.496
& 0.344 & 0.570 & 0.237 & 0.561 \\
& Ours
& \bestcell{0.698} & \bestcell{0.858} & \bestcell{0.646} & \bestcell{0.539}
& \bestcell{0.348} & \bestcell{0.128} & \bestcell{0.151} & \bestcell{0.512}
& \bestcell{0.405} & \bestcell{0.406} & \bestcell{0.578} & \bestcell{0.421}
& \bestcell{0.295} & \bestcell{0.374} & \bestcell{0.181} & \bestcell{0.368} \\

\multirow{2}{*}{DLinear}
& $f_S$
& 0.880 & 0.861 & 0.780 & 0.623
& 0.497 & 0.224 & 0.192 & 0.577
& 0.475 & 0.679 & 0.660 & 0.446
& 0.314 & 0.455 & 0.218 & 0.488 \\
& Ours
& \bestcell{0.704} & \bestcell{0.794} & \bestcell{0.669} & \bestcell{0.514}
& \bestcell{0.394} & \bestcell{0.153} & \bestcell{0.104} & \bestcell{0.494}
& \bestcell{0.407} & \bestcell{0.392} & \bestcell{0.569} & \bestcell{0.393}
& \bestcell{0.279} & \bestcell{0.368} & \bestcell{0.173} & \bestcell{0.350} \\

\multirow{2}{*}{PhaseFormer}
& $f_S$
& 0.893 & 0.904 & 0.756 & 0.711
& 0.469 & 0.232 & 0.236 & 0.623
& 0.486 & 0.684 & 0.646 & 0.509
& 0.352 & 0.548 & 0.244 & 0.579 \\
& Ours
& \bestcell{0.677} & \bestcell{0.875} & \bestcell{0.642} & \bestcell{0.525}
& \bestcell{0.361} & \bestcell{0.152} & \bestcell{0.133} & \bestcell{0.478}
& \bestcell{0.378} & \bestcell{0.382} & \bestcell{0.570} & \bestcell{0.405}
& \bestcell{0.311} & \bestcell{0.385} & \bestcell{0.186} & \bestcell{0.369} \\

\bottomrule
\end{tabular}
}
\end{table*}

\subsection{Main Results}
\begin{table*}[t]
\captionsetup{font=normalsize}
\setlength{\heavyrulewidth}{1.5pt}
\setlength{\cmidrulewidth}{0.5pt}
\centering
\caption{Ablation study on four datasets using iTransformer as the backbone. MSE results are reported. 
We follow the same compact scenario abbreviations as in Table~\ref{tab:backbone}.}
\label{tab:ablation}

\setlength{\tabcolsep}{3pt}
\renewcommand{\arraystretch}{1.1}
\footnotesize
\resizebox{\linewidth}{!}{%
\begin{tabular}{cccccccccccccccccc}
\toprule

\multirow{3}{*}{$\mathcal{L}_{\text{SSM-PL}}$} 
& \multirow{3}{*}{$\mathcal{L}_{\text{SEA}}$}
& \multicolumn{4}{c}{Air Quality}
& \multicolumn{4}{c}{PPG-DaLiA}
& \multicolumn{4}{c}{Bay Area Traffic}
& \multicolumn{4}{c}{ETT} \\

\cmidrule(lr){3-6}\cmidrule(lr){7-10}\cmidrule(lr){11-14}\cmidrule(lr){15-18}

& & B$\to$S & T$\to$B & G$\to$T & S$\to$G
& 1$\to$2 & 3$\to$6 & 5$\to$10 & 14$\to$4
& S$\to$A & U$\to$W & A$\to$U & W$\to$S
& H1$\to$H2 & H2$\to$H1 & M1$\to$M2 & M2$\to$M1 \\
\midrule

\xmark & \xmark
& 0.875 & 0.893 & 0.762 & 0.632
& 0.484 & 0.218 & 0.217 & 0.527
& 0.455 & 0.670 & 0.661 & 0.479
& 0.361 & 0.578 & 0.224 & 0.616 \\

\checkmark & \xmark
& 0.745 & 0.883 & 0.672 & \secondcell{0.556}
& 0.407 & 0.174 & 0.184 & \secondcell{0.502}
& 0.433 & 0.434 & 0.645 & 0.451
& \secondcell{0.320} & 0.446 & 0.205 & 0.447 \\

\xmark & \checkmark
& \secondcell{0.717} & \secondcell{0.882} & \secondcell{0.650} & 0.563
& \secondcell{0.389} & \secondcell{0.165} & \secondcell{0.149} & 0.508
& \secondcell{0.427} & \secondcell{0.397} & \secondcell{0.606} & \secondcell{0.444}
& 0.323 & \secondcell{0.418} & \secondcell{0.200} & \secondcell{0.411} \\

\checkmark & \checkmark
& \bestcell{0.686} & \bestcell{0.872} & \bestcell{0.645} & \bestcell{0.523}
& \bestcell{0.361} & \bestcell{0.145} & \bestcell{0.135} & \bestcell{0.481}
& \bestcell{0.392} & \bestcell{0.388} & \bestcell{0.571} & \bestcell{0.411}
& \bestcell{0.308} & \bestcell{0.387} & \bestcell{0.189} & \bestcell{0.381} \\

\bottomrule
\end{tabular}%
}

\vspace{0.25em}
\begin{minipage}{\linewidth}
\scriptsize
\emph{Note:} Lower is better. Darker and lighter blue backgrounds denote the best and second-best results, respectively.
\end{minipage}

\end{table*}
Comprehensive experimental results on four datasets are presented in 
Tables~\ref{tab:comparison1} and~\ref{tab:comparison2}, covering diverse adaptation scenarios including cross-city, cross-subject, cross-season, and cross-area. We compare our method with six UDA baselines and four SFDA baselines, and several observations can be made:
1) Across all datasets and adaptation settings, our method consistently achieves the best performance, with relative reductions in MSE and MAE ranging from 1\% to 22\% over the strongest baselines. Compared to the source model, substantially larger gains with over 40\% relative MSE reductions are observed for the Summer$\to$Winter transfer in the Bay Area Traffic dataset, demonstrating strong adaptation capability. These results validate the synergy between local guidance from the target-domain self-supervised model and global guidance induced by the SEA pattern.
2) Performance gains are more pronounced in challenging scenarios, such as Summer$\rightarrow$Winter transfer and cross-subject adaptation from a male subject (V3) to a female subject (V6), demonstrating the robustness of our approach under severe domain shifts.
3) Existing SFDA methods are not designed for forecasting tasks and thus generally exhibit limited adaptation performance. In contrast, the UDA forecasting method DAF achieves the strongest performance among baselines in most scenarios, second only to our method. In addition, EDEN benefits from modeling inter-channel correlations and performs relatively well on multi-channel datasets such as Bay Area Traffic.

\subsection{Evaluation Under Different Backbones}

We conduct evaluations on the same four datasets across 16 adaptation scenarios and report the MSE results. We use three well-established TSF models: iTransformer~\cite{liu2023itransformer}, PatchTST~\cite{nie2022time}, and DLinear~\cite{zeng2023transformers}, which represent temporal dynamics through time-token, patch-token, and channel-token modeling, respectively. We further include a latest patch-token based model, PhaseFormer~\cite{niu2025phaseformer}, to examine the generality of our method on newer architectures. As shown in Table~\ref{tab:backbone}, our method consistently outperforms the source model $f_S$ across all datasets, adaptation scenarios, and backbone architectures. Quantitatively, the relative improvements over $f_S$ reach up to 42.1\%, 41.0\%, 45.8\%, and 44.2\% for iTransformer, PatchTST, DLinear, and PhaseFormer, respectively. These results demonstrate consistently substantial improvements regardless of the underlying architecture, validating the model-agnostic nature and broad applicability of our method.

\subsection{Additional Experiments}

\textbf{Ablation Study.}\label{sec.exp.ablation}
Table~\ref{tab:ablation} analyzes the contribution of each loss. 
When both losses are removed, the source model $f_S$ is zero-shot transferred to the target domain, leading to degraded performance under domain shift. 
Using either $\mathcal{L}_{\text{SSM-PL}}$ or $\mathcal{L}_{\text{SEA}}$ improves this baseline, reducing the average MSE by 12.4\% and 15.3\%, respectively: the former provides short-horizon pseudo-label supervision from target input, while the latter encourages long-horizon predictions to preserve the target-domain SEA pattern. 
Combining the two losses achieves the best results, yielding a 19.8\% average MSE reduction over zero-shot $f_S$ and a further 8.4\% reduction over the $\mathcal{L}_{\text{SSM-PL}}$ only variant. This demonstrates their complementary roles, as $\mathcal{L}_{\text{SSM-PL}}$ provides phase information which is not captured by $\mathcal{L}_{\text{SEA}}$.
Notably, $\mathcal{L}_{\text{SEA}}$ is more beneficial for longer horizons, with the additional mean MSE reduction over the $\mathcal{L}_{\text{SSM-PL}}$ only variant increasing from 4.78\% at $H=24$ to 14.70\% at $H=300$, suggesting that SEA patterns provide more effective fine-grained spectral guidance for long-horizon forecasting.


\begin{figure}[t!]
    \centering
    \includegraphics[width=\linewidth]{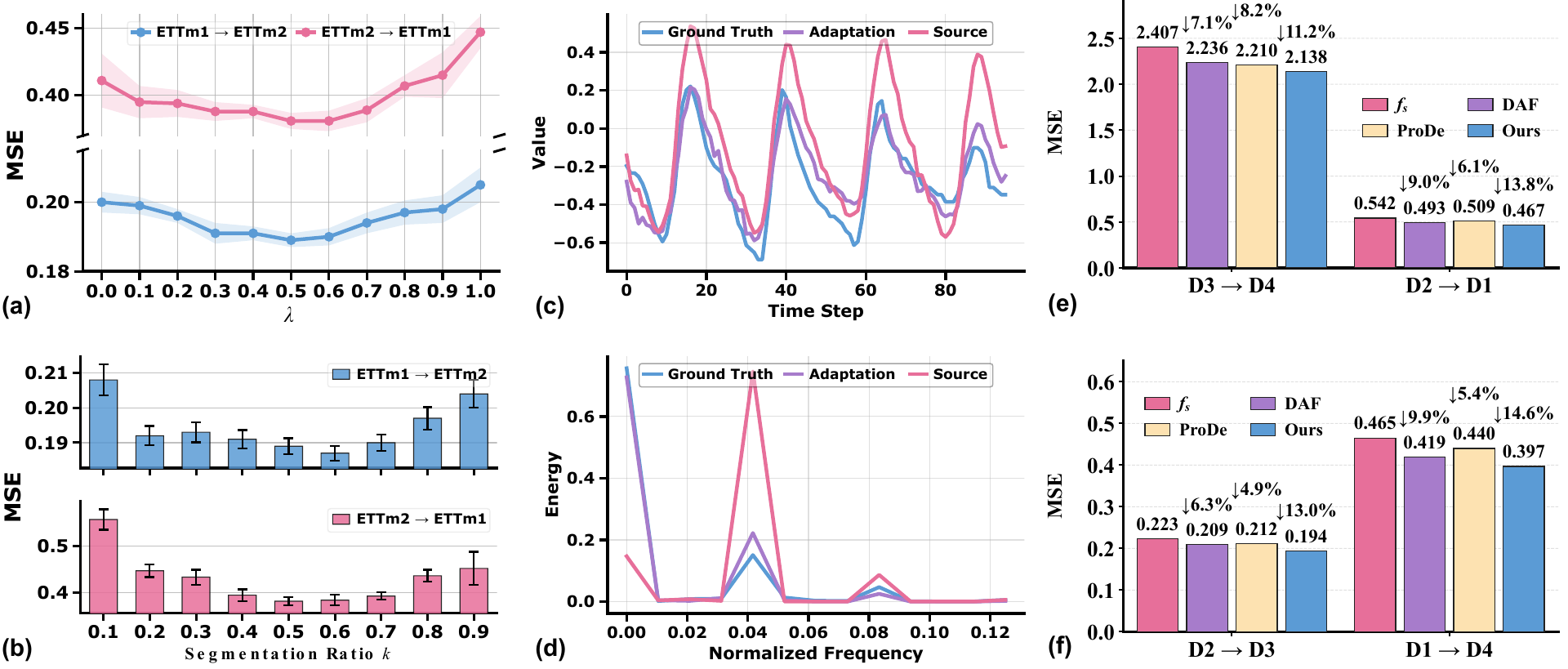}
    \caption{(a) Sensitivity to the score weight $\lambda$.
    (b) Sensitivity to the segmentation ratio $k$.
    (c) and (d) present temporal and spectral comparisons of adaptation results on ETTm2$\to$ETTm1, respectively.
    (e) and (f) evaluate the cross-domain adaptation performance of $f_S$, ProDe, DAF, and our method on the non-stationary datasets ILI and Exchange, respectively. Percentages indicate the relative MSE reduction compared with $f_S$.}
    \label{fig:sensitivity_case}
\end{figure}

\textbf{Sensitivity Analysis and Case Study.}
\label{exp:sensitivity}
We study the effects of the score weight $\lambda$ and the segmentation ratio $k$ on the ETTm1$\rightarrow$ETTm2 and ETTm2$\rightarrow$ETTm1 settings with iTransformer as the backbone. We report results averaged over five runs with different random seeds. As shown in Figure~\ref{fig:sensitivity_case}(a), $\lambda=0$ or $\lambda=1$ reduces the objective to pure $\mathcal{L}_{\text{SEA}}$ or pure $\mathcal{L}_{\text{SSM-PL}}$, both leading to degraded performance. In contrast, $\lambda \in [0.3,0.6]$ consistently yields the best results, confirming that the two losses provide collaborative supervision. Figure~\ref{fig:sensitivity_case}(b) shows that $k$ controls the trade-off between pseudo-label accuracy and pseudo-label length: a small $k$ makes the self-supervised task difficult, whereas a large $k$ produces accurate but overly short pseudo-labels. The moderate choice $k=0.5$ offers a good balance, and we therefore keep $k=0.5$ fixed in all other experiments without tuning. Finally, Figure~\ref{fig:sensitivity_case}(c,d) presents a case study on ETTm2$\to$ETTm1. The adapted prediction better matches the ground truth in the time domain, which evidences SEA alignment effectiveness. Additional examples is in Appendix~\ref{apx:forecast_visualization}.

\textbf{Evaluation on Non-Stationary Datasets.}
The proposed SEA pattern models the spectral correspondence between short- and long-horizon signal pair, without assuming that the spectral characteristics of the underlying time series remain stable. To further evaluate its effectiveness under non-stationary setting, we conduct experiments on two widely used datasets ILI and Exchange in the literature~\cite{liu2023adaptive,fan2024deep}, comparing our method against three baselines: $f_s$ zero-shot, DAF (the strongest UDA-TSF baseline), and ProDe (the strongest SFDA baseline), as identified in Tables~\ref{tab:comparison1} and~\ref{tab:comparison2}. Exchange contains daily exchange rates from 1990 to 2016, while ILI records weekly influenza-like illness ratios from 2002 to 2021, with forecasting horizons of 96 and 36, respectively. We chronologically divide each
dataset into four non-overlapping domains (D1 to D4), based on which we evaluate cross-domain adaptation between different periods. As shown in Fig.~\ref{fig:sensitivity_case}(e) and (f), our method consistently achieves the lowest MSE across all adaptation scenarios, reducing MSE by 11.2\%--14.6\% compared with $f_S$ zero-shot and by 3.3\%--7.2\% compared with the strongest competing baseline. These results demonstrate the robustness of our method to real-world non-stationary.

\textbf{Exploration of Frequency Shift on Synthetic Data.}
\label{sec:synthetic_shift}
To investigate the limitation of SEA under spectral drift, we construct a synthetic benchmark with one stationary source domain ($D_S$) and two target domains ($D_G$ and $D_A$) with different frequency-shift patterns. Each episode contains 192 time steps, with 96 history steps and 96 forecasting steps. We generate 2,000 episodes per domain with randomly sampled initial phases and Gaussian noise. The source domain $D_S$ consists of sinusoidal signals with a fixed frequency $f_0=1/24$. The two target domains share the same initial frequency $f_0$ and frequency change magnitude $\Delta f=d/96$, where $d\in\{0.5,2,4\}$ controls the shift severity, but differ in how the frequency changes: (1) Gradual frequency drift ($D_G$), where the frequency gradually increases from $f_0$ to $f_0+\Delta f$ throughout the sequence, and (2) Abrupt frequency shift ($D_A$), where the frequency suddenly jumps from $f_0$ to $f_0+\Delta f$ at a randomly selected point within the forecasting window. Detailed generation formulas are provided in the Appendix~\ref{apx:synthetic_shift} .

\begin{wraptable}{r}{0.455\columnwidth}
    \vspace{-10pt}
    \centering
    \caption{MSE comparison under synthetic frequency shifts. Best results are bolded.}
    \label{tab:synthetic_shift}
    \vspace{-5pt}
    \scriptsize
    \setlength{\tabcolsep}{4pt}
    \renewcommand{\arraystretch}{1.15}
    \resizebox{0.99\linewidth}{!}{
        \begin{tabular}{@{}ccrrrr@{}}
            \toprule
            $d$ & Domain & $f_S$ & DAF & ProDe & Ours \\
            \midrule
            0.5 & $D_S\to D_G$ & 0.679 & 0.355 & 0.375 & \textbf{0.311} \\
                & $D_S\to D_A$ & 0.367 & 0.338 & 0.342 & \textbf{0.327} \\
            \midrule
            2   & $D_S\to D_G$ & 0.788 & 0.401 & 0.450 & \textbf{0.332} \\
                & $D_S\to D_A$ & 0.445 & 0.435 & 0.433 & \textbf{0.429} \\
            \midrule
            4   & $D_S\to D_G$ & 0.656 & 0.415 & 0.405 & \textbf{0.306} \\
                & $D_S\to D_A$ & 0.450 & 0.442 & 0.445 & \textbf{0.436} \\
            \bottomrule
        \end{tabular}
    }
    \vspace{-10pt}
\end{wraptable}

The results are presented in Table~\ref{tab:synthetic_shift}, our method consistently achieves the lowest MSE across all shift types and severity levels. For gradual frequency drift ($D_G$), where the frequency change is observable in the input window, our method reduces MSE by 55.1\% over the $f_S$ zero-shot and 18.0\% over the strongest baseline on average. In contrast, for abrupt regime shifts ($D_A$) occurring entirely within the forecasting window, the improvements decrease to 5.9\% and 1.8\%, respectively. 
These results indicate that although SEA avoids negative transfer under abrupt frequency shifts that are unobservable in history, its performance gains are substantially reduced in such challenging cross-domain scenarios.

\section{Conclusion}
We present the first exploration of SFDA in TSF. 
Leveraging a unique characteristic of TSF, we train a self-supervised model in the target domain that provides reliable short-horizon pseudo labels. 
However, the adaptation objective remains long-horizon forecasting for the source model. 
To facilitate long-horizon source model adaptation via short-horizon supervision, we introduce the SEA pattern to model spectral correspondence between time series spanning different horizons.
Different from direct spectrum alignment, SEA serves as a bridge between short-horizon pseudo-label supervision and long-horizon source model adaptation. 
Our results highlight SEA as a core mechanism for transferring reliable local guidance to global forecasting adaptation in the source-free setting.

\textbf{Limitations and Extensions} 
This work is currently limited to time series forecasting and has not yet examined whether the proposed SEA pattern generalizes to other sequence learning tasks. Moreover,
as observed in our synthetic experiments, SEA provides limited improvements when frequency shifts occur only within the forecasting window. To address this limitation, a promising future direction is to explore utilization of SEA under test-time adaptation settings, where the model can continuously adapt to newly observed time steps.

\newpage
\begin{ack}
This work is supported by the Natural Sciences and Engineering Research Council of Canada (NSERC), Discovery Grants program.
\end{ack}

\bibliographystyle{unsrtnat}
\bibliography{reference}

\newpage
\appendix
\section*{Appendix}

\section{Theoretical Justification of the SEA Proxy}
\label{app:sea_proxy}

Our method uses the input-induced SEA pattern
$\mathbf{SEA}(\mathbf{x}_{1:L/2},\mathbf{x})$
as a proxy for the unavailable label-induced SEA pattern
$\mathbf{SEA}(\mathbf{y}_{1:L/2},\mathbf{y})$.
Here, we provide a theoretical analysis to show that the discrepancy between these two SEA patterns can be bounded under two explicit assumptions on the target-domain spectra.

Let
\begin{equation}
p_x^s(i) = \bar{E}_{\mathbf{x}_{1:L/2}}(f_i^{(s)}), \quad
p_x^l(j) = \bar{E}_{\mathbf{x}}(f_j^{(l)}),
\end{equation}
denote the normalized spectral energy at the $i$-th
short-window frequency bin and the $j$-th long-window
frequency bin, respectively.
We define $p_y^s(i)$ and $p_y^l(j)$ analogously
for $(\mathbf{y}_{1:L/2},\mathbf{y})$.

\paragraph{Assumption 1 (Bounded spectral variation).}
The normalized spectral variation between the input and
forecasting windows is bounded:
\begin{equation}
\|p_x^s-p_y^s\|_\infty \leq \delta_s, \quad
\|p_x^l-p_y^l\|_\infty \leq \delta_l.
\end{equation}
This assumption allows non-stationary spectral evolution,
provided that the input--future spectral variations
remain bounded.

\paragraph{Assumption 2 (Non-degenerate short-window spectrum).}
The normalized spectral energy at each short-window
frequency bin is lower-bounded:
\begin{equation}
\min_i\{p_x^s(i),p_y^s(i)\}\geq m>0.
\end{equation}
This condition prevents the SEA coefficients from becoming unbounded.
In practice, it is guaranteed by the $\epsilon$-stabilization term, since the normalized spectral
energies are nonnegative and thus $m=\epsilon>0$
provides a valid lower bound.

\paragraph{Proposition (Bounded SEA proxy discrepancy).}
Under Assumptions 1 and 2, the discrepancy between
the input-induced and label-induced SEA patterns satisfies
\begin{equation}
\big\|
\mathbf{SEA}(\mathbf{x}_{1:L/2},\mathbf{x})
-\mathbf{SEA}(\mathbf{y}_{1:L/2},\mathbf{y})
\big\|_{\max}
\leq
\frac{\delta_l}{m}+\frac{\delta_s}{m^2},
\label{eq:sea_proxy_bound}
\end{equation}
where $\|A\|_{\max}=\max_{i,j}|A_{ij}|$.

\begin{proof}
For brevity, denote
\begin{equation}
\mathbf{S}_x = \mathbf{SEA}(\mathbf{x}_{1:L/2},\mathbf{x}),\quad
\mathbf{S}_y = \mathbf{SEA}(\mathbf{y}_{1:L/2},\mathbf{y}).
\end{equation}
According to the SEA definition in Eq.~\eqref{eq:weight},
\begin{equation}
[\mathbf{S}_x]_{(i,j)}
=w(i,j)\frac{p_x^l(j)}{p_x^s(i)},\quad
[\mathbf{S}_y]_{(i,j)}
=w(i,j)\frac{p_y^l(j)}{p_y^s(i)},
\end{equation}
where $0<w(i,j)\leq 1$.
For each frequency pair $(i,j)$, we have
\begin{equation}
\begin{aligned}
&|[\mathbf{S}_x]_{(i,j)}-[\mathbf{S}_y]_{(i,j)}|
=w(i,j)\left|
\frac{p_x^l(j)}{p_x^s(i)}
-\frac{p_y^l(j)}{p_y^s(i)}
\right|\\
&\leq w(i,j)\Bigg(
\frac{|p_x^l(j)-p_y^l(j)|}{p_x^s(i)}+
\frac{p_y^l(j)|p_x^s(i)-p_y^s(i)|}
{p_x^s(i)p_y^s(i)}
\Bigg)\\
&\leq \frac{\delta_l}{m}
+\frac{\delta_s}{m^2},
\end{aligned}
\end{equation}
where the last inequality follows from
Assumptions 1 and 2, together with
$0<w(i,j)\leq 1$ and
$0\leq p_y^l(j)\leq 1$.
Therefore,
\begin{equation}
\|\mathbf{S}_x-\mathbf{S}_y\|_{\max}
=\max_{i,j}|[\mathbf{S}_x]_{(i,j)}-[\mathbf{S}_y]_{(i,j)}|
\leq \frac{\delta_l}{m}+\frac{\delta_s}{m^2}.
\qedhere
\end{equation}
\end{proof}

\paragraph{Discussion.}
The above result establishes an explicit upper bound
on the SEA proxy discrepancy in terms of the
input--future spectral variations $\delta_s$ and
$\delta_l$ and the minimum short-window spectral
energy $m$.
The bound also characterizes a limitation of the proxy.
An abrupt frequency shift occurring only in the future
window can increase $\delta_s$ and $\delta_l$,
resulting in a looser discrepancy bound.
This is consistent with our synthetic frequency-shift
experiment shown in Fig.~\ref{fig:sensitivity_case}(e,f)
and Table~\ref{tab:synthetic_shift}, in which such shifts
severely limit the improvement obtained from SEA alignment.

\section{Additional Method Details}
\label{apx:method_details}

This appendix provides complementary details of the proposed source-free adaptation procedure. We first summarize the two-stage adaptation pipeline, and then describe how the same SEA-based objective can be applied when the input length and forecasting horizon are different.

\subsection{Detailed Adaptation Process}
\label{apx:detailed_adaptation}

\begin{figure}[!htbp]
    \centering
    \includegraphics[width=\linewidth]{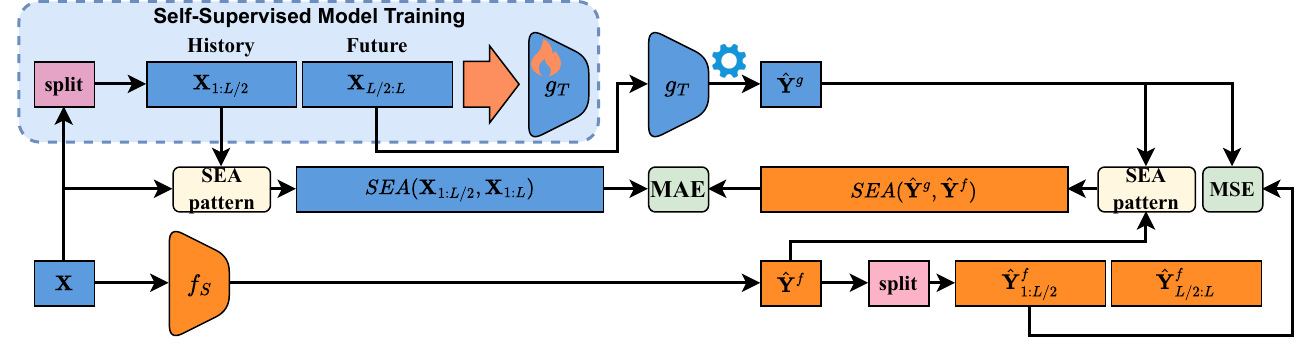}
    \caption{Overview of the proposed SEA-guided source-free adaptation framework.}
    \label{fig:framework}
\end{figure}

Fig.~\ref{fig:framework} summarizes the overall adaptation pipeline. Given an unlabeled target dataset $\mathcal{D}_T$ and a source forecasting model $f_S$ pre-trained on the source domain, the proposed method proceeds in two stages.

\textbf{Stage I: Target-domain self-supervised training.}
For each target sequence $\mathbf{x}\in\mathcal{D}_T$, we apply temporal segmentation to obtain $(\mathbf{x}^{(1)},\mathbf{x}^{(2)})$. The auxiliary target model $g_T$ is trained to predict $\mathbf{x}^{(2)}$ from $\mathbf{x}^{(1)}$ by minimizing the self-supervised forecasting loss. This stage only uses target input and does not require target labels.

\textbf{Stage II: Source model adaptation with local supervision and SEA alignment.}
After Stage I, $g_T$ is fixed and used to generate reliable short-horizon pseudo labels. For a target example $\mathbf{x}$, $g_T$ produces a pseudo-label prediction $\hat{\mathbf{y}}^{g}$, while the source model $f_S$ produces a long-horizon prediction $\hat{\mathbf{y}}^{f}$. We then update $f_S$ with two complementary objectives. The SSM-PL loss locally matches the early part of $\hat{\mathbf{y}}^{f}$ to $\hat{\mathbf{y}}^{g}$, while the SEA loss aligns $\mathrm{SEA}(\hat{\mathbf{y}}^{g},\hat{\mathbf{y}}^{f})$ with the input-induced pattern $\mathrm{SEA}(\mathbf{x}^{(1)},\mathbf{x})$. The overall objective is
\begin{equation}
    \mathcal{L}=\lambda\mathcal{L}_{\mathrm{SSM\text{-}PL}}+(1-\lambda)\mathcal{L}_{\mathrm{SEA}},
\end{equation}
where $\lambda$ controls the contribution of the local pseudo-label loss and the global SEA alignment loss.

\subsection{Extension to General TSF Settings}
\label{apx:general-case}

In the main text, we use the simplified setting $L=H$ for clarity, where $L$ is the historical input length and $H$ is the forecasting horizon. Here, we describe the general case with arbitrary $L$ and $H$. For notation simplicity, we use the experimental setting $k=0.5$ and denote $L_g=\lfloor L/2\rfloor$, so that $\mathbf{x}^{(1)}=\mathbf{x}_{1:L_g}$ and $g_T$ produces a pseudo label $\hat{\mathbf{y}}^g$ with length $L_g$. The case with other segmentation ratios follows by replacing $L_g$ with $\lfloor kL\rfloor$.

The local pseudo-label supervision is always applied on the overlapping horizon:
\begin{equation}
    \mathcal{L}_{\mathrm{SSM\text{-}PL}}
    =\mathrm{MSE}\!\left(
    \hat{\mathbf{y}}^{f}_{1:m},\hat{\mathbf{y}}^{g}_{1:m}
    \right),
    \qquad
    m=\min(H,L_g).
    \label{eq:app_general_ssmpl}
\end{equation}
The SEA alignment is adjusted according to the relative lengths of $L$, $H$, and $L_g$.

\textbf{Case 1: $L < H$.}
The source model prediction is longer than both the pseudo label and the accessible target input. The prediction-induced SEA pattern and the input-induced SEA pattern have different long-horizon frequency resolutions:
\begin{equation}
\begin{aligned}
\mathrm{SEA}(\hat{\mathbf{y}}^{g},\hat{\mathbf{y}}^{f})
&\in\mathbb{R}^{(\lfloor L_g/2\rfloor+1)\times(\lfloor H/2\rfloor+1)},\\
\mathrm{SEA}(\mathbf{x}^{(1)},\mathbf{x})
&\in\mathbb{R}^{(\lfloor L_g/2\rfloor+1)\times(\lfloor L/2\rfloor+1)}.
\end{aligned}
\end{equation}
To compare these two patterns, we introduce a spectral downsampling operator along the long-horizon frequency axis:
\begin{equation}
\mathcal{D}_{H\rightarrow L}:
\mathbb{R}^{(\lfloor L_g/2\rfloor+1)\times(\lfloor H/2\rfloor+1)}
\rightarrow
\mathbb{R}^{(\lfloor L_g/2\rfloor+1)\times(\lfloor L/2\rfloor+1)}.
\end{equation}
The SEA loss is then defined as
\begin{equation}
\mathcal{L}_{\mathrm{SEA}}
=\mathrm{MAE}\!\left(
\mathcal{D}_{H\rightarrow L}\!\left[\mathrm{SEA}(\hat{\mathbf{y}}^{g},\hat{\mathbf{y}}^{f})\right],
\mathrm{SEA}(\mathbf{x}^{(1)},\mathbf{x})
\right).
\label{eq:app_case_l_less_h}
\end{equation}

\textbf{Case 2: $L \geq H$.}
In this setting, the accessible target input is not shorter than the forecasting horizon. Two subcases arise depending on whether the pseudo-label horizon $L_g$ is shorter or longer than $H$.

\textit{(i) $L_g \leq H$.}
The pseudo label is the shorter sequence and the source prediction is the longer sequence. We use the first $H$ time steps of the target input as the long sequence for constructing the input-induced SEA pattern:
\begin{equation}
\mathcal{L}_{\mathrm{SEA}}
=\mathrm{MAE}\!\left(
\mathrm{SEA}(\hat{\mathbf{y}}^{g},\hat{\mathbf{y}}^{f}),
\mathrm{SEA}(\mathbf{x}^{(1)},\mathbf{x}_{1:H})
\right).
\label{eq:app_case_lg_le_h}
\end{equation}

\textit{(ii) $L_g > H$.}
The source prediction is shorter than the pseudo label. Thus, the pseudo label-induced SEA pattern is constructed by treating $\hat{\mathbf{y}}^{f}$ as the short sequence and $\hat{\mathbf{y}}^{g}$ as the long sequence. The input-induced counterpart is constructed from the first $H$ steps of $\mathbf{x}^{(1)}$ and the full $\mathbf{x}^{(1)}$:
\begin{equation}
\mathcal{L}_{\mathrm{SEA}}
=\mathrm{MAE}\!\left(
\mathrm{SEA}(\hat{\mathbf{y}}^{f},\hat{\mathbf{y}}^{g}),
\mathrm{SEA}(\mathbf{x}^{(1)}_{1:H},\mathbf{x}^{(1)})
\right).
\label{eq:app_case_lg_gt_h}
\end{equation}

Across all cases, the core mechanism remains unchanged. We use reliable short-horizon pseudo labels to provide local supervision and use input-induced SEA patterns to provide global spectral structural guidance for adapting $f_S$ without source data or target labels.

\section{Reproduction Details}
\label{apx:reproduction_details}

This appendix reports the datasets, cross-domain adaptation scenarios, backbone models, baseline methods, implementation details, evaluation metrics, and hyperparameter settings.

\subsection{Dataset Descriptions}
\label{apx:dataset_descriptions}

Our empirical evaluation covers four real-world multivariate time series forecasting benchmarks. 
Each benchmark defines domains in a different way, including cities, subjects, seasons, and transformer stations. 
Table~\ref{tab:dataset_summary} summarizes the dataset characteristics and cross-domain adaptation settings.

\begin{table}[!htbp]
\centering
\caption{Summary of datasets and cross-domain adaptation settings.}
\label{tab:dataset_summary}
\small
\setlength{\tabcolsep}{3.2pt}
\renewcommand{\arraystretch}{1}
\begin{tabularx}{\linewidth}{@{}l c c l X@{}}
\toprule
\textbf{Dataset}
& \textbf{D}
& \textbf{Forecast length}
& \textbf{Frequency}
& \textbf{Cross-domain scenario} \\
\midrule
Air Quality
& 12 & 24 & Hourly
& We treat each city as a separate domain and evaluate B$\rightarrow$S, T$\rightarrow$B, G$\rightarrow$T, and S$\rightarrow$G. \\
\midrule
PPG-DaLiA
& 8 & 300 & Varying
& We treat each subject as a separate domain and evaluate S1$\rightarrow$S2, S3$\rightarrow$S6, S5$\rightarrow$S10, and S14$\rightarrow$S4. \\
\midrule
Traffic
& 862 & 96 & Hourly
& We treat each season as a separate domain and evaluate Spring$\rightarrow$Autumn, Summer$\rightarrow$Winter, Autumn$\rightarrow$Summer, and Winter$\rightarrow$Spring. \\
\midrule
ETTh1 / ETTh2
& 7 & 96 & Hourly
& We treat each station as a separate domain and evaluate ETTh1$\rightarrow$ETTh2 and ETTh2$\rightarrow$ETTh1. \\
\midrule
ETTm1 / ETTm2
& 7 & 96 & 15 min
& We treat each station as a separate domain and evaluate ETTm1$\rightarrow$ETTm2 and ETTm2$\rightarrow$ETTm1. \\
\midrule
ILI
& 7 & 36 & Weekly
& We divide the data into four chronological domains and evaluate D3$\rightarrow$D4 and D2$\rightarrow$D1. \\
\midrule
Exchange
& 8 & 96 & Daily
& We divide the data into four chronological domains and evaluate D2$\rightarrow$D3 and D1$\rightarrow$D4. \\
\bottomrule
\end{tabularx}
\vspace{0.2em}
\footnotesize
\raggedright
\emph{Note:}
$D$ denotes the number of variates.
Forecast length denotes the number of predicted time steps.
Frequency denotes the sampling interval.
For PPG-DaLiA, sampling intervals vary across variables.
For Air Quality, B, T, G, and S denote Beijing, Tianjin,
Guangzhou, and Shenzhen, respectively.
For ILI and Exchange, D1--D4 denote four chronologically
ordered, non-overlapping periods.
\end{table}

\textbf{Air Quality Dataset.}
The air quality dataset~\cite{zheng2015forecasting} is collected from the Urban Air project, covering the period from May~1,~2014 to April~30,~2015. 
It contains multi-source measurements, including air quality data, meteorological data, and weather forecast data. 
The dataset includes four major Chinese cities: Beijing (B), Tianjin (T), Guangzhou (G), and Shenzhen (S). 
We use all air quality stations and treat each city as a domain. 
Following the original setting, we employ air quality and meteorological variables for forecasting, and apply Z-score normalization~\cite{jain1988algorithms} independently for each city domain.

\textbf{PPG-DaLiA Dataset.}
The PPG-DaLiA dataset~\cite{PpgDalia495} is a publicly available multimodal physiological dataset for PPG-based heart rate estimation. 
It contains physiological and motion data recorded from 15 volunteers using both a chest-worn device and a wrist-worn device. 
The chest-worn device provides electrocardiogram, respiration, and tri-axial acceleration signals, while the wrist-worn device provides blood volume pulse, electrodermal activity, body temperature, and tri-axial acceleration signals. 
We treat each subject as an individual domain and construct cross-subject domain adaptation scenarios. 
Z-score normalization is applied independently for each subject domain.

\textbf{Traffic Dataset.}
The Traffic dataset~\cite{lai2018modeling} records hourly road occupancy rates from 862 sensors deployed on San Francisco Bay Area freeways. 
Following standard long-term forecasting protocols, we formulate it as a high-dimensional multivariate forecasting task. 
Since the dataset is not originally designed for domain adaptation, we construct seasonal domains according to the timestamp of each sample: Spring, Summer, Autumn, and Winter. 
This setting evaluates cross-domain adaptation under realistic seasonal distribution shifts.

\textbf{ETT Dataset Series.}
The Electricity Transformer Temperature (ETT) dataset~\cite{zhou2021informer} contains two-year monitoring data collected from two transformer stations in China. 
It consists of seven channels, including power load features and oil temperature. 
The four subsets are ETTh1, ETTh2, ETTm1, and ETTm2, where ``h'' denotes hourly sampling, ``m'' denotes 15-minute sampling, and ``1'' and ``2'' denote different transformer stations. 
We adopt these subsets as station-level domains and evaluate cross-station adaptation.

\textbf{Exchange Dataset.}
The Exchange dataset~\cite{lai2018modeling} contains daily exchange rates of eight foreign currencies from 1990 to 2016.
It consists of eight channels, each representing the exchange rate of a different currency.
We chronologically divide the dataset into four non-overlapping periods (D1--D4), treating each period as a separate domain.
We evaluate two cross-period adaptation scenarios: D2$\rightarrow$D3 and D1$\rightarrow$D4.

\textbf{ILI Dataset.}
The Influenza-Like Illness (ILI) dataset~\cite{wu2021autoformer} contains weekly records of influenza-like illness in the United States from 2002 to 2021, collected by the Centers for Disease Control and Prevention (CDC).
It consists of seven channels describing influenza activity and related statistics.
We chronologically divide the dataset into four non-overlapping periods (D1--D4), treating each period as a separate domain.
We evaluate two adaptation scenarios: D3$\rightarrow$D4 and D2$\rightarrow$D1.

\subsection{Backbones and Baselines}
\label{apx:backbones_baselines}

We use iTransformer as the primary forecasting backbone and additionally evaluate representative architectures, including PatchTST, DLinear, and PhaseFormer, to verify that the proposed adaptation strategy is not tied to a specific forecasting model. 
Table~\ref{tab:backbone_code} summarizes the backbone models and their official code links.

\begin{table}[!htbp]
\centering
\caption{Backbone models used in our experiments.}
\label{tab:backbone_code}
\small
\setlength{\tabcolsep}{12pt}
\renewcommand{\arraystretch}{0.9}
\begin{tabularx}{\linewidth}{@{}l l X@{}}
\toprule
\textbf{Backbone} & \textbf{Type} & \textbf{Code} \\
\midrule
iTransformer \cite{liu2023itransformer} & Transformer based & \url{https://github.com/thuml/iTransformer} \\
\midrule
PatchTST \cite{nie2022time} & Patch based & \url{https://github.com/yuqinie98/PatchTST} \\
\midrule
DLinear \cite{zeng2023transformers} & Linear based & \url{https://github.com/cure-lab/LTSF-Linear} \\
\midrule
PhaseFormer \cite{niu2025phaseformer} & Phase domain & \url{https://github.com/neumyor/PhaseFormer_TSL} \\
\bottomrule
\end{tabularx}
\end{table}

For baseline comparisons, we include 13 representative domain adaptation methods from two most-related adaptation settings: UDA methods for time series data and SFDA methods originally developed for classification or time series classification. 
Specifically, for UDA methods, we adopt DAF, ACON, DANN-RNN, AdaRNN, EDEN, RAINCOAT, TransPL, and CauDiTS. 
For SFDA methods, we adopt MAPU, TERSE, SF(DA)$^2$, ProDe, and DUET. 
Table~\ref{tab:baseline_code} summarizes the baseline methods, references, and public code availability.

\begin{table}[!htbp]
\centering
\caption{Baseline methods used in our experiments.}
\label{tab:baseline_code}
\footnotesize
\setlength{\tabcolsep}{10pt}
\renewcommand{\arraystretch}{0.9}
\begin{tabularx}{\linewidth}{@{}l l X@{}}
\toprule
\textbf{Baseline} & \textbf{Setting} & \textbf{Code} \\
\midrule
DAF \cite{jin2022domain} & UDA for TSF &
\url{https://github.com/leejoonhun/daf} \\
\midrule
AdaRNN \cite{du2021adarnn} & UDA for TSF &
\url{https://github.com/jindongwang/transferlearning/tree/master/code/deep/adarnn} \\
\midrule
DANN-RNN \cite{ganin2016domain} & UDA for time series &
\url{https://github.com/GRAAL-Research/domain_adversarial_neural_network}; RNN forecasting variant implemented by us \\
\midrule
RAINCOAT \cite{he2023domain} & UDA for time series &
\url{https://github.com/mims-harvard/Raincoat} \\
\midrule
ACON \cite{liu2024boosting} & UDA for time series &
\url{https://github.com/iLearn-Lab/NeurIPS24-ACON} \\
\midrule
EDEN \cite{liubreakthrough} & UDA for time series &
\url{https://github.com/iLearn-Lab/NeurIPS25-EDEN} \\
\midrule
TransPL \cite{kim2025transpl} & UDA for time series &
\url{https://github.com/eai-lab/TransPL} \\
\midrule
CauDiTS \cite{sun2024caudits} & UDA for time series &
Implemented according to the original paper \\
\midrule
MAPU \cite{ragab2023source} & SFDA for TS classification &
\url{https://github.com/mohamedr002/MAPU_SFDA_TS} \\
\midrule
TERSE \cite{xu2025unraveling} & SFDA for TS classification &
\url{https://github.com/Tokenmw/TERSE-master} \\
\midrule
SF(DA)$^2$ \cite{hwang2024sfda2} & SFDA for classification &
\url{https://github.com/shinyflight/SFDA2} \\
\midrule
ProDe \cite{tang2024proxy} & SFDA for classification &
\url{https://github.com/tntek/source-free-domain-adaptation} \\
\midrule
DUET \cite{lee2025duet} & SFDA for classification &
\url{https://github.com/l3umblee/duet-sfda} \\
\bottomrule
\end{tabularx}
\vspace{0.2em}
\footnotesize
\raggedright
\emph{Note:}
For methods not originally designed for forecasting, we replace the classification head with a forecasting head and optimize them using the same regression objective and forecasting horizon.
\end{table}

\subsection{Experiment Setup}
\label{app:implementation}

The experiments are implemented on the PyTorch platform using an Intel\textsuperscript{\textregistered} Xeon\textsuperscript{\textregistered} Silver 4210R CPU @ 2.40\,GHz and an NVIDIA GeForce RTX A5000 GPU with 24\,GB memory.
We primarily adopt iTransformer as the backbone architecture in our experiments, and additionally conduct evaluations on other representative time series forecasting models, including DLinear, PatchTST, and PhaseFormer.
All models are trained using the Adam optimizer~\cite{kingma2015adam} with the same batch size 32. 
The initial learning rate is selected from 
$\{1\times10^{-4}, 5\times10^{-4}, 1\times10^{-3}, 5\times10^{-3}\}$ 
based on validation performance, and is decayed by a factor of $0.5$ every 2 epochs.
To prevent overfitting, the dropout rate is set to $0.2$.
For fairness, the same hyperparameter settings are adopted for all cross-domain time series forecasting methods in the experiments.
All models are trained and evaluated 5 times using different random seeds, and the average performance is reported in terms of mean squared error (MSE) and mean absolute error (MAE), defined as
\begin{equation}
\mathrm{MSE} \;=\; \frac{1}{N}\sum_{n=1}^{N}\big\|\hat{\mathbf{y}}_{n}-\mathbf{y}_{n}\big\|_{2}^{2},
\qquad
\mathrm{MAE} \;=\; \frac{1}{N}\sum_{n=1}^{N}\big\|\hat{\mathbf{y}}_{n}-\mathbf{y}_{n}\big\|_{1},
\end{equation}
where $N$ denotes the number of test samples, and $\hat{\mathbf{y}}_{n}$ and $\mathbf{y}_{n}$ are the predicted and ground-truth forecasting sequences of the $n$-th sample, respectively.

\subsection{Hyperparameter Selection}
\label{apx:hyperparameter_selection}

We use a unified hyperparameter configuration across datasets and adaptation scenarios unless otherwise specified.
The key method-specific hyperparameters are the segmentation ratio $k$, the balancing weight $\lambda$, and the SEA Gaussian kernel bandwidth $\sigma$.
Table~\ref{tab:hyperparameter_summary} summarizes the main hyperparameter settings and the corresponding sensitivity analysis results.

\begin{table}[htbp]
\centering
\caption{Summary of the main hyperparameter settings and sensitivity analysis results.}
\label{tab:hyperparameter_summary}
\footnotesize
\setlength{\tabcolsep}{10pt}
\renewcommand{\arraystretch}{1.12}
\begin{tabularx}{\linewidth}{
    @{}
    >{\centering\arraybackslash}p{0.12\linewidth}
    >{\raggedright\arraybackslash}p{0.29\linewidth}
    >{\raggedright\arraybackslash}X
    @{}
}
\specialrule{1.1pt}{0pt}{0pt}
\textbf{Parameter}
& \textbf{Description}
& \textbf{Setting and sensitivity result} \\
\specialrule{0.9pt}{0pt}{0pt}

Optimizer
& Optimization algorithm
& Adam optimizer~\cite{kingma2015adam} is used for all models. \\
\midrule

$B$
& Batch size
& Fixed to $32$ in all experiments. \\
\midrule

$lr$
& Initial learning rate
& Search range: $\{1{\times}10^{-4}, 5{\times}10^{-4}, 1{\times}10^{-3}, 5{\times}10^{-3}\}$; selected by validation performance. \\
\midrule

$\eta$
& Learning rate decay coefficient
& $\eta=0.5$, decayed every $2$ epochs. \\
\midrule

$p_{\mathrm{drop}}$
& Dropout rate
& Fixed to $0.2$ to prevent overfitting. \\
\midrule

Seeds
& Number of independent runs
& Results are averaged over $5$ random seeds. \\
\midrule

$k$
& Segmentation ratio for the self-supervised target-domain forecasting task
& Search range: $[0,1]$. Across $2$ scenarios, $k\in[0.4,0.7]$ performs consistently well, with the best result at $k=0.5$. We fix $k=0.5$ in all $16$ scenarios. \\
\midrule

$\lambda$
& Balancing weight between $\mathcal{L}_{\mathrm{SSM\text{-}PL}}$ and $\mathcal{L}_{\mathrm{SEA}}$
& Search range: $[0,1]$. Across $2$ scenarios, $\lambda\in[0.3,0.6]$ performs consistently well; $\lambda=0.5$ and $0.6$ yield nearly identical best average performance. We fix $\lambda=0.5$ in all $16$ scenarios. \\
\midrule

$\sigma$
& Bandwidth of the Gaussian kernel weight in SEA pattern estimation
& Search range: $[0.01/L,100/L]$. Across $4$ scenarios, $\sigma\in[0.8/L,1.5/L]$ performs consistently well, with the best result at $\sigma=1/L$. We fix $\sigma=1/L$ in all $16$ scenarios. \\

\specialrule{1.1pt}{0pt}{0pt}
\end{tabularx}
\end{table}

\section{Synthetic Benchmark Generation Process for Frequency Shift}
\label{apx:synthetic_shift}

We provide the detailed formula of the synthetic benchmark used in Sec.~\ref{sec:synthetic_shift}. Each episode consists of $T=192$ time steps, where the first 96 steps serve as the input $\mathbf{x}=z_{0:95}$ and the remaining 96 steps as the forecasting target $\mathbf{y}=z_{96:191}$. We generate 2,000 episodes per domain, independently sampling the initial phase $\phi\sim\mathcal{U}(0,2\pi)$ and Gaussian noise $\epsilon_t\sim\mathcal{N}(0,0.05^2)$ at each time step.

\textbf{Stationary Source Domain ($D_S$).}
The source domain consists of sinusoidal signals with a fixed frequency $f_0=1/24$, generated as
\begin{equation}
    z_t^S = \sin(\phi+2\pi f_0t)+\epsilon_t,
    \quad t=0,\ldots,191.
\end{equation}

\textbf{Non-Stationary Target Domains ($D_G$ and $D_A$).}
We construct two target domains with different frequency-shift patterns, sharing the same initial frequency $f_0$ and frequency change magnitude $\Delta f=d/96$, where $d\in\{0.5,2,4\}$ controls the shift severity.

For the gradual frequency drift domain ($D_G$), the instantaneous frequency increases linearly from $f_0$ to $f_0+\Delta f$ throughout the sequence:
\begin{equation}
    f_t^G = f_0+\Delta f\frac{t}{191}.
\end{equation}
For the abrupt frequency shift domain ($D_A$), the frequency remains fixed at $f_0$ before suddenly changing to $f_0+\Delta f$ at a randomly selected time step $s$ within the forecasting window where $s\sim\operatorname{DiscreteUniform}\{96,\ldots,191\}$:
\begin{equation}
    f_t^A =
    \begin{cases}
        f_0, & t<s,\\
        f_0+\Delta f, & t\geq s,
    \end{cases}
\end{equation}
Given the time-varying frequencies, the target signals are generated by accumulating the instantaneous frequency into the signal phase:
\begin{equation}
    z_t^j = \sin\left(
    \phi+2\pi\sum_{u=0}^{t-1}f_u^j
    \right)+\epsilon_t,
    \quad j\in\{G,A\}.
\end{equation}
For $D_G$, the frequency drift is observable within the input window, whereas for $D_A$, the frequency shift occurs only within the forecasting window and cannot be directly observed from the history.

\textbf{Cross-Domain Evaluation.}
We evaluate adaptation from the stationary source domain to each non-stationary target domain, i.e., $D_S\to D_G$ and $D_S\to D_A$, under three severity levels $d\in\{0.5,2,4\}$. All methods are evaluated using MSE over the 96-step forecasting window.

\section{More Experiment Results}

\label{apx:additional_results}


\subsection{Cross-domain under PhaseFormer backbone}
\begin{table*}[!htbp]
\captionsetup{font=normalsize}
\setlength{\heavyrulewidth}{1.5pt}
\centering
\caption{Cross-domain evaluation on Air Quality/PPG-DaLiA under PhaseFormer backbone.}
\label{tab:comparison_phaseformer1}
\setlength{\tabcolsep}{3.5pt}
\renewcommand{\arraystretch}{1.15}
\resizebox{\textwidth}{!}{%
\begin{tabular}{cllcccccccccccccccc}
\toprule

\multirow{3}{*}{} & \multirow{3}{*}{Methods} & \multirow{3}{*}{Venue}
& \multicolumn{8}{c}{Air Quality}
& \multicolumn{8}{c}{PPG-DaLiA} \\
\cmidrule(lr){4-11}\cmidrule(lr){12-19}

& & & \multicolumn{2}{c}{B$\rightarrow$S} & \multicolumn{2}{c}{T$\rightarrow$B}
  & \multicolumn{2}{c}{G$\rightarrow$T} & \multicolumn{2}{c}{S$\rightarrow$G}
  & \multicolumn{2}{c}{S1$\rightarrow$S2} & \multicolumn{2}{c}{S3$\rightarrow$S6}
  & \multicolumn{2}{c}{S5$\rightarrow$S10} & \multicolumn{2}{c}{S14$\rightarrow$S4} \\

& & & MSE & MAE & MSE & MAE
  & MSE & MAE & MSE & MAE
  & MSE & MAE & MSE & MAE
  & MSE & MAE & MSE & MAE \\
\midrule

\multirow{1}{*}{} & Source Only & --
& 0.893 & 0.815 & 0.904 & 0.686
& 0.756 & 0.627 & 0.711 & 0.596
& 0.469 & 0.476 & 0.232 & 0.334
& 0.236 & 0.339 & 0.623 & 0.614 \\
\midrule

\multirow{8}{*}{\rotatebox{90}{UDA-TSF}} 
& DANN-RNN & JMLR16
& 0.721 & 0.583 & 0.895 & 0.621
& 0.728 & 0.569 & 0.585 & 0.512
& 0.446 & 0.458 & 0.206 & 0.313
& 0.178 & 0.296 & 0.535 & 0.571 \\

& AdaRNN & CIKM21
& 0.715 & 0.577 & 0.886 & 0.617
& 0.699 & 0.556 & 0.557 & 0.503
& 0.394 & 0.431 & \secondcell{0.171} & 0.307
& 0.163 & 0.276 & 0.507 & 0.523 \\

& DAF & ICML22
& 0.701 & 0.560 & 0.889 & 0.618
& 0.660 & 0.542 & \secondcell{0.533} & \secondcell{0.472}
& \secondcell{0.367} & 0.417 & 0.176 & 0.291
& 0.154 & 0.276 & 0.502 & 0.519 \\

& RAINCOAT & ICML23
& 0.777 & 0.585 & 0.901 & 0.655
& 0.741 & 0.574 & 0.614 & 0.542
& 0.458 & 0.465 & 0.218 & 0.323
& 0.188 & 0.312 & 0.521 & 0.569 \\

& CauDiTS & ICML24
& 0.708 & \secondcell{0.558} & 0.884 & 0.615
& \secondcell{0.653} & 0.554 & 0.537 & 0.479
& 0.382 & 0.425 & 0.184 & 0.301
& \secondcell{0.150} & \secondcell{0.271} & 0.496 & 0.516 \\

& ACON & NeurIPS24
& 0.782 & 0.679 & 0.897 & 0.625
& 0.738 & 0.582 & 0.602 & 0.515
& 0.469 & 0.471 & 0.213 & 0.320
& 0.187 & 0.306 & 0.527 & 0.573 \\

& TransPL & ICML25
& 0.713 & 0.581 & 0.887 & 0.620
& 0.681 & \secondcell{0.540} & 0.562 & 0.485
& 0.388 & 0.419 & 0.190 & \secondcell{0.288}
& 0.167 & 0.286 & 0.511 & 0.555 \\

& EDEN & NeurIPS25
& 0.707 & 0.573 & \secondcell{0.883} & \secondcell{0.613}
& 0.721 & 0.566 & 0.551 & 0.494
& 0.462 & \secondcell{0.416} & 0.210 & 0.318
& 0.181 & 0.302 & \secondcell{0.494} & 0.565 \\
\midrule

\multirow{6}{*}{\rotatebox{90}{SFDA}} 
& MAPU & KDD23
& 0.828 & 0.800 & 0.901 & 0.626
& 0.746 & 0.603 & 0.612 & 0.523
& 0.461 & 0.472 & 0.216 & 0.321
& 0.203 & 0.331 & 0.518 & 0.570 \\

& $\text{SF(DA)}^2$ & ICLR24
& 0.746 & 0.637 & 0.889 & 0.618
& 0.687 & 0.552 & 0.578 & 0.509
& 0.447 & 0.459 & 0.209 & 0.319
& 0.194 & 0.318 & 0.506 & 0.563 \\

& TERSE & KDD25
& 0.793 & 0.688 & 0.894 & 0.614
& 0.711 & 0.563 & 0.586 & 0.512
& 0.455 & 0.465 & 0.203 & 0.316
& 0.204 & 0.334 & 0.508 & 0.564 \\

& ProDe & ICLR25
& \secondcell{0.692} & 0.623 & 0.891 & 0.620
& 0.662 & 0.548 & 0.570 & 0.505
& 0.372 & 0.418 & 0.198 & 0.305
& 0.184 & 0.304 & 0.512 & \secondcell{0.512} \\

& DUET & NeurIPS25
& 0.786 & 0.684 & 0.898 & 0.622
& 0.727 & 0.568 & 0.594 & 0.518
& 0.464 & 0.456 & 0.204 & 0.314
& 0.197 & 0.312 & 0.516 & 0.562 \\

& \textbf{Ours} & --
& \bestcell{0.677} & \bestcell{0.554} & \bestcell{0.875} & \bestcell{0.606}
& \bestcell{0.642} & \bestcell{0.529} & \bestcell{0.525} & \bestcell{0.467}
& \bestcell{0.361} & \bestcell{0.395} & \bestcell{0.152} & \bestcell{0.239}
& \bestcell{0.133} & \bestcell{0.257} & \bestcell{0.478} & \bestcell{0.491} \\

\bottomrule
\end{tabular}%
}

\vspace{0.25em}
\begin{minipage}{\textwidth}
\scriptsize
\emph{Note:} Lower is better. Darker and lighter blue backgrounds denote the best and second-best results, respectively.
\end{minipage}

\end{table*}

\begin{table*}[ht!]
\captionsetup{font=normalsize}
\setlength{\heavyrulewidth}{1.5pt}
\centering
\caption{Cross-domain on Bay Area Traffic/ETT datasets under PhaseFormer backbone. 
For ETT, H1/H2 denote ETTh1/ETTh2, and M1/M2 denote ETTm1/ETTm2.}
\label{tab:comparison_phaseformer2}
\setlength{\tabcolsep}{3.5pt}
\renewcommand{\arraystretch}{1.15}
\resizebox{\textwidth}{!}{%
\begin{tabular}{cllcccccccccccccccc}
\toprule

\multirow{3}{*}{} & \multirow{3}{*}{Methods} & \multirow{3}{*}{Venue}
& \multicolumn{8}{c}{Bay Area Traffic}
& \multicolumn{8}{c}{ETT} \\
\cmidrule(lr){4-11}\cmidrule(lr){12-19}

& & & \multicolumn{2}{c}{Spr.$\to$Aut.} & \multicolumn{2}{c}{Sum.$\to$Win.}
  & \multicolumn{2}{c}{Aut.$\to$Sum.} & \multicolumn{2}{c}{Win.$\to$Spr.}
  & \multicolumn{2}{c}{H1$\to$H2} & \multicolumn{2}{c}{H2$\to$H1}
  & \multicolumn{2}{c}{M1$\to$M2} & \multicolumn{2}{c}{M2$\to$M1} \\

& & & MSE & MAE & MSE & MAE
  & MSE & MAE & MSE & MAE
  & MSE & MAE & MSE & MAE
  & MSE & MAE & MSE & MAE \\
\midrule

\multirow{1}{*}{} & Source Only & --
& 0.486 & 0.440 & 0.684 & 0.529
& 0.646 & 0.529 & 0.509 & 0.477
& 0.352 & 0.391 & 0.548 & 0.498
& 0.244 & 0.325 & 0.579 & 0.483 \\
\midrule

\multirow{8}{*}{\rotatebox{90}{UDA-TSF}} 
& DANN-RNN & JMLR16
& 0.439 & 0.338 & 0.443 & 0.437
& 0.649 & 0.410 & 0.445 & 0.458
& 0.324 & 0.365 & 0.405 & 0.421
& 0.202 & 0.279 & 0.410 & 0.411 \\

& AdaRNN & CIKM21
& 0.442 & \secondcell{0.331} & 0.429 & 0.443
& 0.645 & 0.417 & 0.424 & 0.454
& 0.320 & 0.363 & 0.399 & 0.413
& 0.199 & 0.278 & 0.389 & 0.407 \\

& DAF & ICML22
& \secondcell{0.398} & 0.337 & 0.421 & 0.428
& 0.602 & \secondcell{0.404} & \secondcell{0.414} & \secondcell{0.383}
& 0.319 & 0.362 & 0.398 & 0.414
& 0.196 & 0.276 & 0.386 & 0.399 \\

& RAINCOAT & ICML23
& 0.449 & 0.372 & 0.509 & 0.465
& 0.651 & 0.413 & 0.468 & 0.472
& 0.341 & 0.378 & 0.443 & 0.446
& 0.217 & 0.293 & 0.536 & 0.464 \\

& CauDiTS & ICML24
& 0.413 & 0.336 & \secondcell{0.415} & 0.421
& 0.604 & 0.408 & 0.416 & 0.386
& 0.321 & \secondcell{0.361} & \secondcell{0.392} & \secondcell{0.410}
& \secondcell{0.193} & \secondcell{0.275} & \secondcell{0.384} & \secondcell{0.397} \\

& ACON & NeurIPS24
& 0.445 & 0.343 & 0.466 & 0.451
& 0.656 & 0.415 & 0.446 & 0.456
& 0.334 & 0.375 & 0.435 & 0.441
& 0.212 & 0.289 & 0.501 & 0.448 \\

& TransPL & ICML25
& 0.421 & 0.339 & 0.424 & \secondcell{0.420}
& \secondcell{0.590} & 0.408 & 0.418 & 0.421
& 0.323 & 0.366 & 0.408 & 0.417
& 0.204 & 0.282 & 0.396 & 0.412 \\

& EDEN & NeurIPS25
& 0.406 & 0.335 & 0.420 & 0.432
& 0.598 & 0.406 & 0.419 & 0.388
& 0.327 & 0.364 & 0.420 & 0.428
& 0.205 & 0.281 & 0.462 & 0.436 \\
\midrule

\multirow{6}{*}{\rotatebox{90}{SFDA}} 
& MAPU & KDD23
& 0.449 & 0.395 & 0.543 & 0.491
& 0.642 & 0.416 & 0.461 & 0.486
& 0.348 & 0.380 & 0.449 & 0.451
& 0.221 & 0.297 & 0.547 & 0.468 \\

& $\text{SF(DA)}^2$ & ICLR24
& 0.421 & 0.361 & 0.518 & 0.477
& 0.629 & 0.423 & 0.433 & 0.475
& 0.338 & 0.372 & 0.469 & 0.463
& 0.209 & 0.287 & 0.509 & 0.455 \\

& TERSE & KDD25
& 0.445 & 0.378 & 0.529 & 0.483
& 0.648 & 0.410 & 0.451 & 0.474
& 0.331 & 0.380 & 0.459 & 0.459
& 0.211 & 0.296 & 0.525 & 0.449 \\

& ProDe & ICLR25
& 0.431 & 0.356 & 0.498 & 0.468
& 0.631 & 0.419 & 0.456 & 0.463
& \secondcell{0.318} & 0.368 & 0.394 & 0.412
& 0.213 & 0.294 & 0.390 & 0.401 \\

& DUET & NeurIPS25
& 0.441 & 0.371 & 0.532 & 0.480
& 0.636 & 0.421 & 0.467 & 0.472
& 0.346 & 0.379 & 0.458 & 0.443
& 0.216 & 0.295 & 0.493 & 0.439 \\

& \textbf{Ours} & --
& \bestcell{0.378} & \bestcell{0.322} & \bestcell{0.382} & \bestcell{0.370}
& \bestcell{0.570} & \bestcell{0.399} & \bestcell{0.405} & \bestcell{0.379}
& \bestcell{0.311} & \bestcell{0.359} & \bestcell{0.385} & \bestcell{0.405}
& \bestcell{0.186} & \bestcell{0.272} & \bestcell{0.369} & \bestcell{0.392} \\

\bottomrule
\end{tabular}%
}

\vspace{0.25em}
\begin{minipage}{\textwidth}
\scriptsize
\emph{Note:} Lower is better. Darker and lighter blue backgrounds denote the best and second-best results, respectively.
\end{minipage}

\end{table*}

\subsection{Effect of the Gaussian Kernel Bandwidth \texorpdfstring{$\sigma$}{sigma}}
\label{apx:sigma}

\begin{figure}[!htbp]
    \centering
    \includegraphics[width=\linewidth]{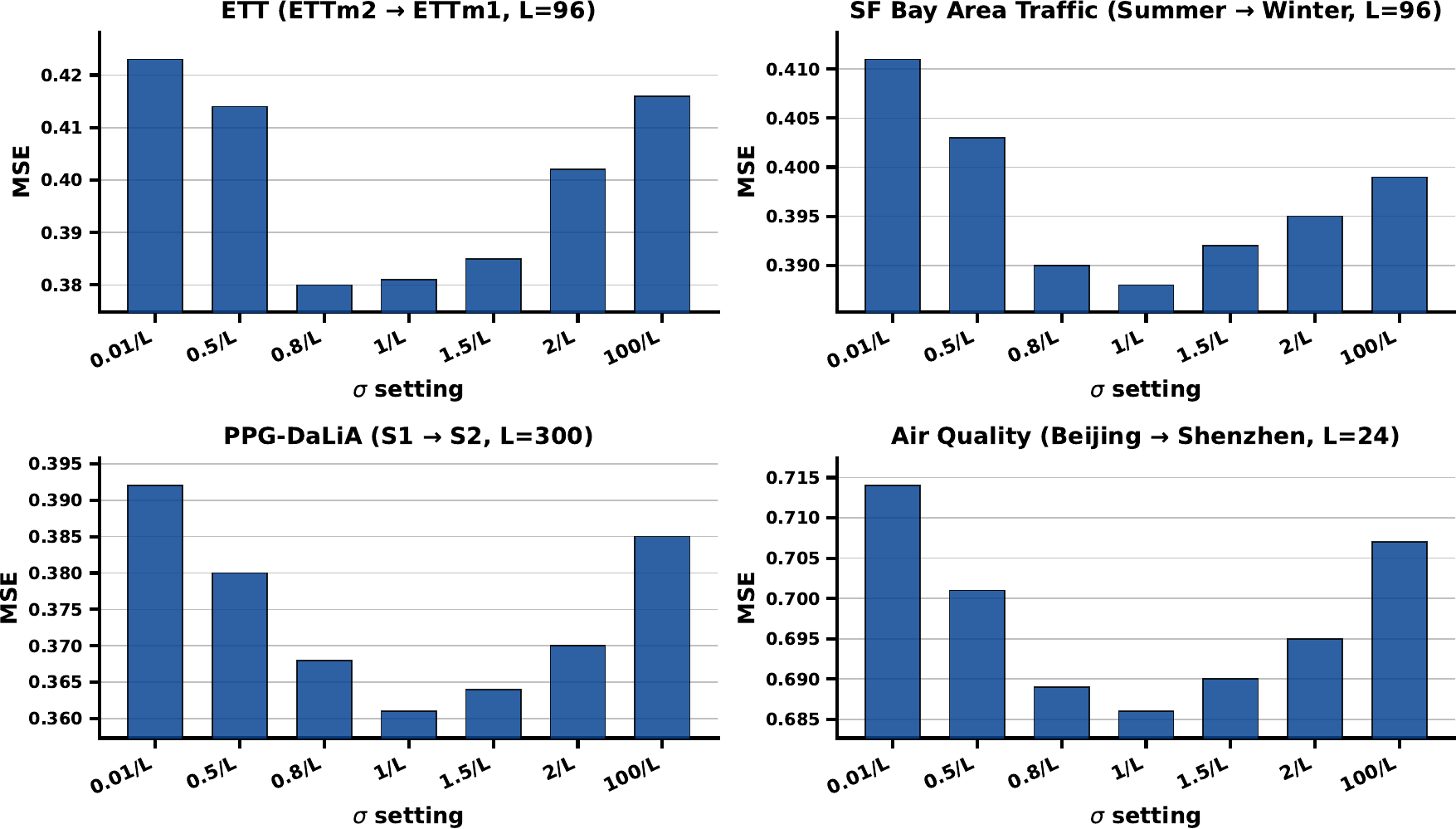}
    \caption{
    Sensitivity analysis of the Gaussian kernel bandwidth $\sigma$ in SEA pattern computation where $L$ represents the forecasting horizon.
    Results are reported on four cross-domain scenarios from four datasets. 
    }
    \label{fig:sigma}
\end{figure}

Given a short sequence of length $L/2$ and a long sequence of length $L$, SEA characterizes how spectral energy is allocated from the coarse frequency grid to the finer one. 
As defined in Eq.~\ref{eq:weight}, we introduce a Gaussian kernel weight to emphasize neighboring frequency bins while suppressing distant ones:
\begin{equation}
    w(i,j)=\exp\!\left(
    -\frac{\big(f_i^{(s)}-f_j^{(l)}\big)^2}{2\sigma^2}
    \right),
\end{equation}
where $\sigma$ controls the locality and smoothness of cross-scale energy allocation. 
Fig.~\ref{fig:sigma} reports the sensitivity analysis of $\sigma$. 
We summarize the main observations as follows.

\paragraph{Too small $\sigma$.}
When $\sigma$ is too small, the kernel becomes overly sharp and approaches a discrete bin-wise correspondence. 
Such a rigid mapping ignores the natural frequency refinement from length $L/2$ to length $L$, where energy from one coarse frequency bin should be distributed to multiple neighboring fine bins.

\paragraph{Too large $\sigma$.}
When $\sigma$ is too large, the kernel becomes overly flat and assigns similar weights to distant frequency bins. 
This weakens the locality of energy allocation and allows spectral energy to diffuse to non-neighboring frequencies, leading to less meaningful cross-scale correspondence.

\paragraph{Moderate $\sigma$ near the $1/L$ scale.}
The frequency resolution of the long sequence is $\Delta f=1/L$, which provides a natural scale for local spectral spreading. 
When $\sigma$ is close to this scale, such as $\sigma\in[0.8/L,1.5/L]$, the kernel preserves locality while avoiding degenerate bin-wise matching.

Based on these observations, we set $\sigma=1/L$ in all experiments.
\newpage
\section{More Visualizations}
\subsection{Additional SEA Pattern Visualizations}
\label{apx:sea_visualization}

\begin{figure}[!htbp]
    \centering
    \begin{subfigure}[t]{0.95\linewidth}
        \centering
        \includegraphics[width=\linewidth]{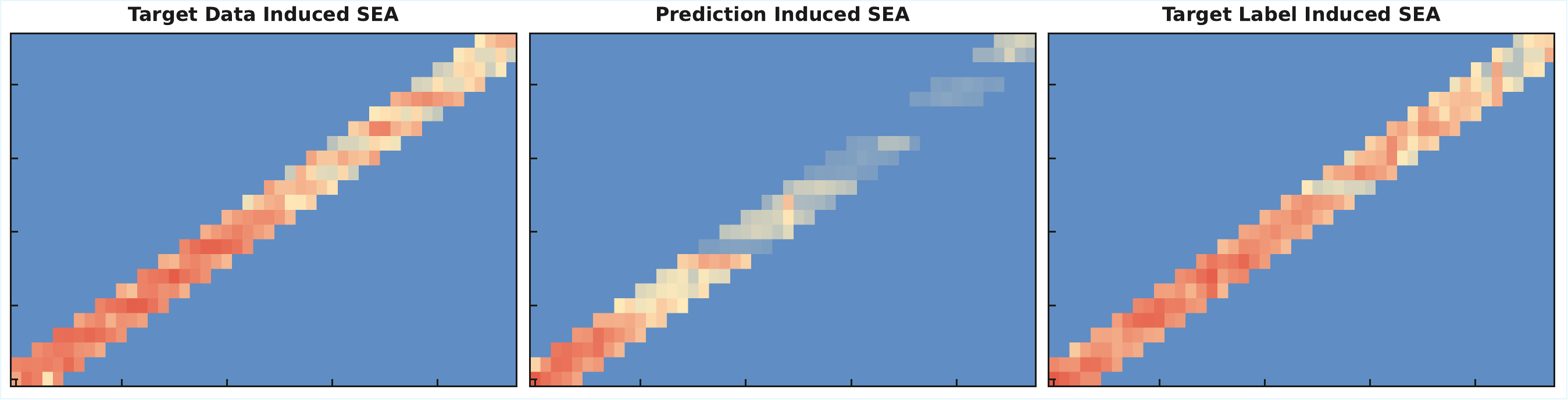}
        \caption{ETT dataset, ETTm1$\rightarrow$ETTm2.}
    \end{subfigure}

    \vspace{0.25cm}
    \begin{subfigure}[t]{0.95\linewidth}
        \centering
        \includegraphics[width=\linewidth]{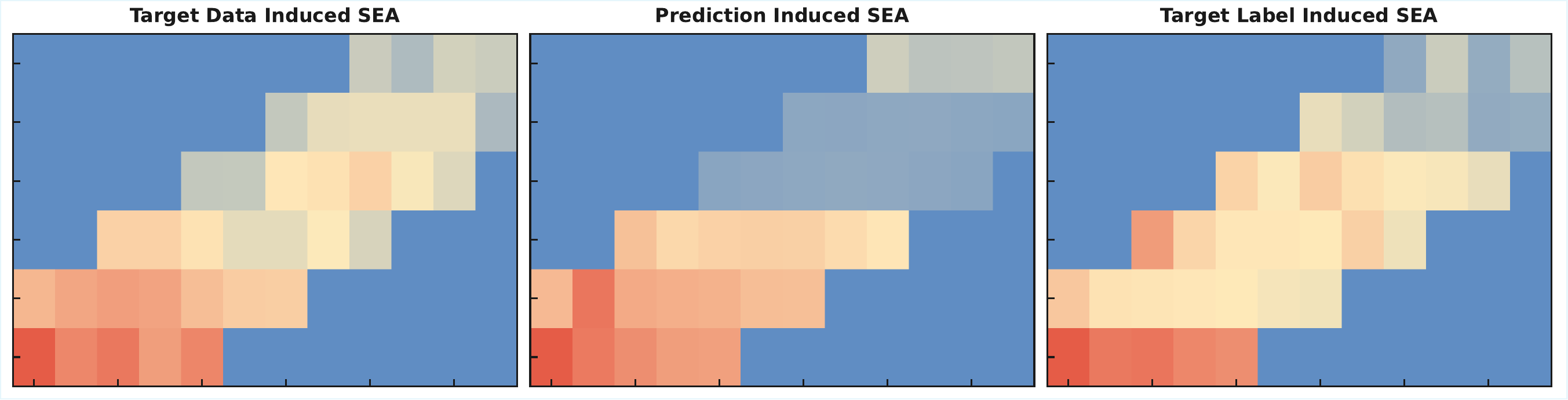}
        \caption{Air Quality dataset, Guangzhou$\rightarrow$Tianjin.}
    \end{subfigure}

    \vspace{0.25cm}
    \begin{subfigure}[t]{0.95\linewidth}
        \centering
        \includegraphics[width=\linewidth]{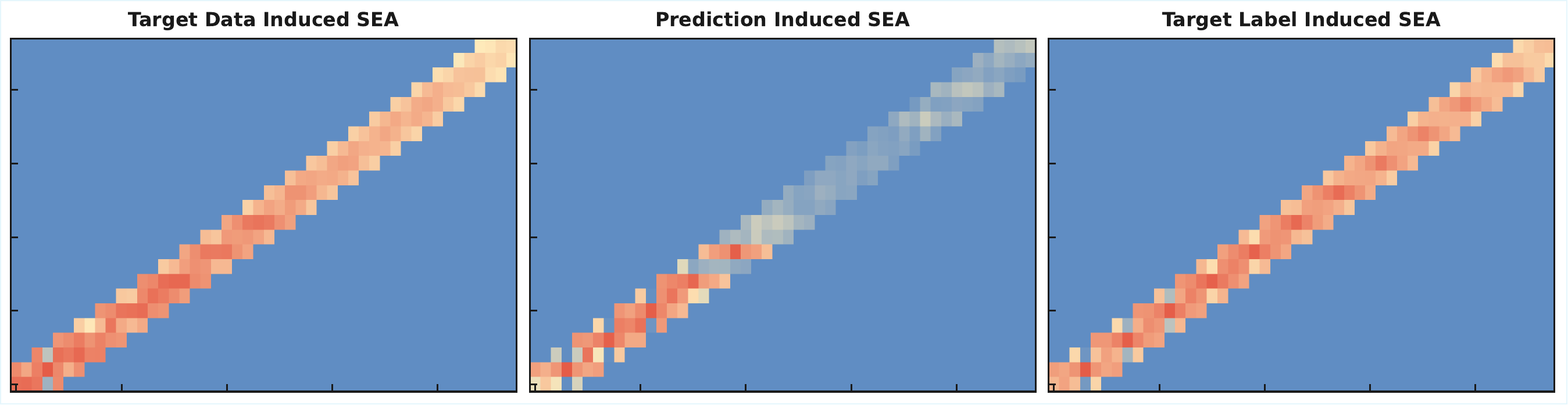}
        \caption{Traffic dataset, Spring$\rightarrow$Autumn.}
    \end{subfigure}

    \vspace{0.25cm}
    \begin{subfigure}[t]{0.95\linewidth}
        \centering
        \includegraphics[width=\linewidth]{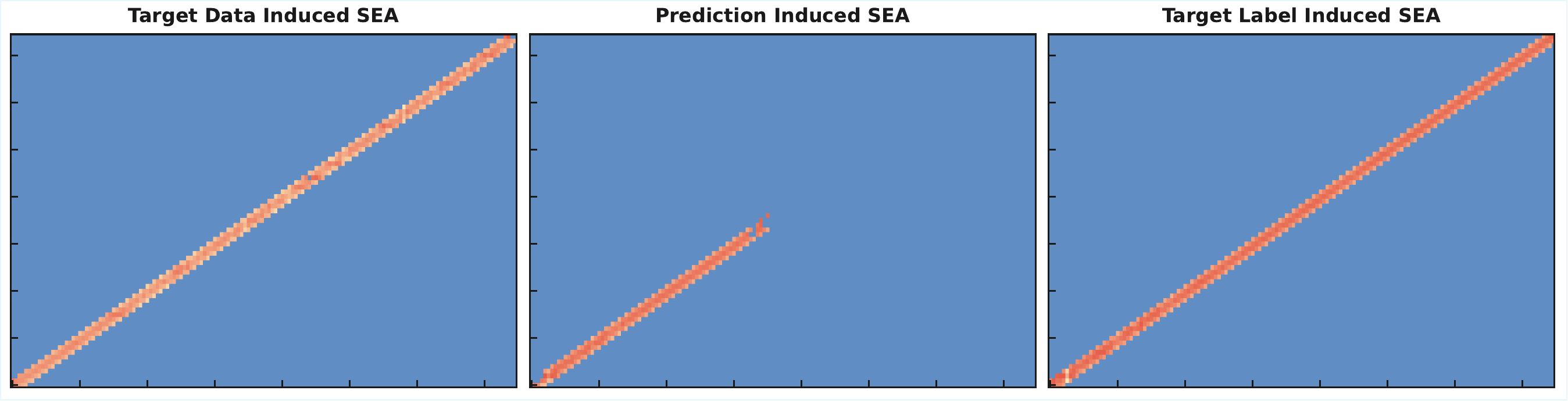}
        \caption{PPG-DaLiA dataset, S1$\rightarrow$S2.}
    \end{subfigure}

    \caption{
    Additional visualizations of three SEA patterns across four datasets. 
    The four panels use different forecasting horizon $L=96$, $24$, $96$, and $300$, respectively. 
    Across different datasets and adaptation scenarios, the target data-induced SEA pattern remains highly consistent with the target label-induced SEA pattern, while the prediction-induced SEA pattern can exhibit visible deviations due to source-model bias under target-domain shifts.
    }
    \label{fig:app_sea_patterns}
\end{figure}

To further verify the consistency of SEA patterns within the target domain, Fig.~\ref{fig:app_sea_patterns} provides additional visualizations across four representative datasets. 
For each cross-domain scenario, we compare the input-induced, prediction-induced, and target label-induced SEA patterns. 
The results show that $\mathbf{SEA}(\mathbf{x}^{(1)},\mathbf{x})$ remains highly consistent with $\mathbf{SEA}(\mathbf{y}^{(1)},\mathbf{y})$ across different domain definitions, including stations, cities, seasons, and subjects.

\subsection{Additional Forecasting Visualizations}
\label{apx:forecast_visualization}

\begin{figure}[!htbp]
    \centering
    \begin{subfigure}[t]{0.95\linewidth}
        \centering
        \includegraphics[width=\linewidth]{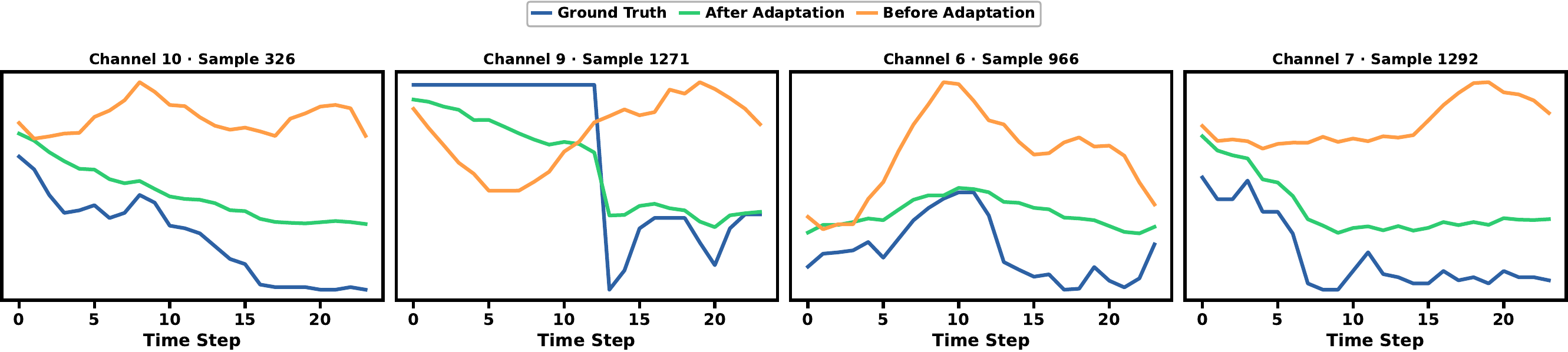}
        \caption{Air Quality, Guangzhou$\rightarrow$Tianjin.}
        \label{fig:air}
    \end{subfigure}

    \vspace{0.25cm}
    \begin{subfigure}[t]{0.95\linewidth}
        \centering
        \includegraphics[width=\linewidth]{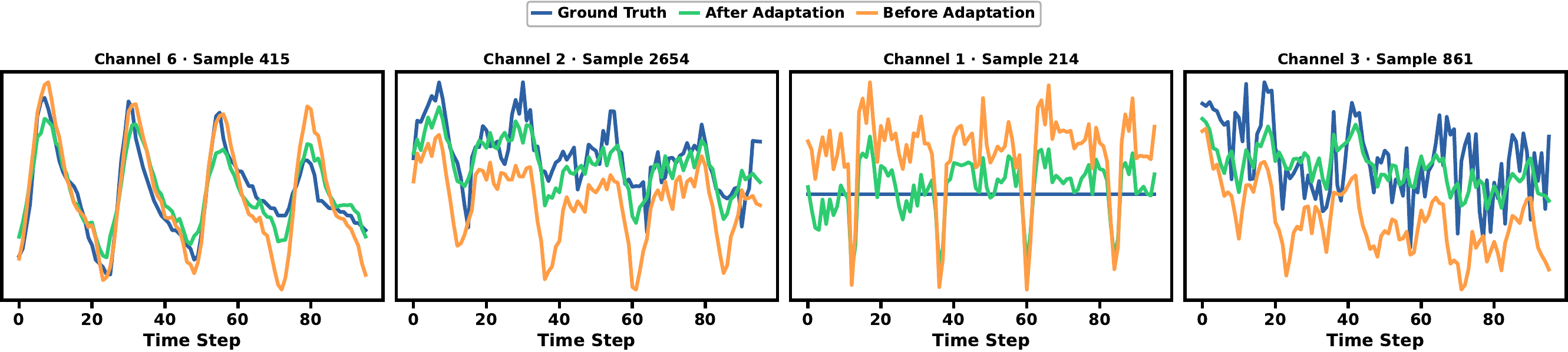}
        \caption{ETT, ETTh1$\rightarrow$ETTh2.}
        \label{fig:ett}
    \end{subfigure}

    \vspace{0.25cm}
    \begin{subfigure}[t]{0.95\linewidth}
        \centering
        \includegraphics[width=\linewidth]{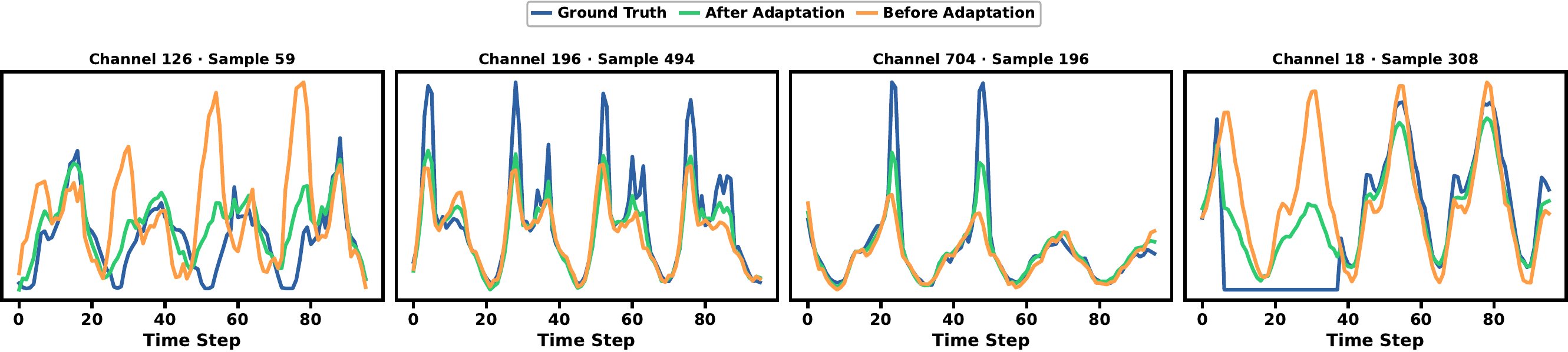}
        \caption{Traffic, Spring$\rightarrow$Autumn.}
        \label{fig:traffic}
    \end{subfigure}

    \vspace{0.25cm}
    \begin{subfigure}[t]{0.95\linewidth}
        \centering
        \includegraphics[width=\linewidth]{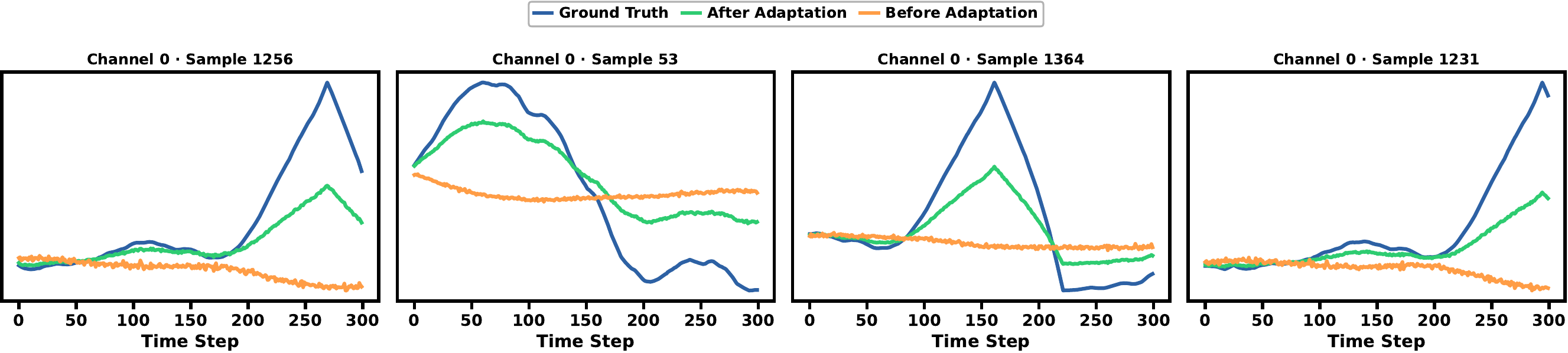}
        \caption{PPG-DaLiA, S1$\rightarrow$S2.}
        \label{fig:ppg}
    \end{subfigure}

    \caption{Additional visualization results for source-free adaptation across four cross-domain forecasting scenarios. The results compare the prediction quality before and after adaptation and show that the proposed method improves the alignment between predicted and ground-truth temporal patterns.}
    \label{fig:multi_domain_vis}
\end{figure}

To further illustrate the effectiveness of the proposed method, we provide additional forecasting visualizations across four representative cross-domain scenarios in Fig.~\ref{fig:multi_domain_vis}. 
These examples compare the predictions before and after adaptation, and qualitatively show that our method better captures the target-domain temporal dynamics and improves the alignment with the ground-truth forecasting curves.

\newpage
\section*{NeurIPS Paper Checklist}

The checklist is designed to encourage best practices for responsible machine learning research, addressing issues of reproducibility, transparency, research ethics, and societal impact. Do not remove the checklist: {\bf The papers not including the checklist will be desk rejected.} The checklist should follow the references and follow the (optional) supplemental material.  The checklist does NOT count towards the page
limit. 

Please read the checklist guidelines carefully for information on how to answer these questions. For each question in the checklist:
\begin{itemize}
    \item You should answer \answerYes{}, \answerNo{}, or \answerNA{}.
    \item \answerNA{} means either that the question is Not Applicable for that particular paper or the relevant information is Not Available.
    \item Please provide a short (1--2 sentence) justification right after your answer (even for \answerNA). 
\end{itemize}

{\bf The checklist answers are an integral part of your paper submission.} They are visible to the reviewers, area chairs, senior area chairs, and ethics reviewers. You will also be asked to include it (after eventual revisions) with the final version of your paper, and its final version will be published with the paper.

The reviewers of your paper will be asked to use the checklist as one of the factors in their evaluation. While \answerYes{} is generally preferable to \answerNo{}, it is perfectly acceptable to answer \answerNo{} provided a proper justification is given (e.g., error bars are not reported because it would be too computationally expensive'' or ``we were unable to find the license for the dataset we used''). In general, answering \answerNo{} or \answerNA{} is not grounds for rejection. While the questions are phrased in a binary way, we acknowledge that the true answer is often more nuanced, so please just use your best judgment and write a justification to elaborate. All supporting evidence can appear either in the main paper or the supplemental material, provided in appendix. If you answer \answerYes{} to a question, in the justification please point to the section(s) where related material for the question can be found.

IMPORTANT, please:
\begin{itemize}
    \item {\bf Delete this instruction block, but keep the section heading ``NeurIPS Paper Checklist"},
    \item  {\bf Keep the checklist subsection headings, questions/answers and guidelines below.}
    \item {\bf Do not modify the questions and only use the provided macros for your answers}.
\end{itemize}


\begin{enumerate}

\item {\bf Claims}
    \item[] Question: Do the main claims made in the abstract and introduction accurately reflect the paper's contributions and scope?
    \item[] Answer: \answerYes{} 
    \item[] Justification: See the abstract part.

\item {\bf Limitations}
    \item[] Question: Does the paper discuss the limitations of the work performed by the authors?
    \item[] Answer: \answerYes{} 
    \item[] Justification: See the Limitation and Extension part of the Conclusion section.

\item {\bf Theory assumptions and proofs}
    \item[] Question: For each theoretical result, does the paper provide the full set of assumptions and a complete (and correct) proof?
    \item[] Answer: \answerYes{} 
    \item[] Justification: See Section~\ref{sec:sea}.

    \item {\bf Experimental result reproducibility}
    \item[] Question: Does the paper fully disclose all the information needed to reproduce the main experimental results of the paper to the extent that it affects the main claims and/or conclusions of the paper (regardless of whether the code and data are provided or not)?
    \item[] Answer: \answerYes{} 
    \item[] Justification: See section~\ref{sec:exp_setting} and Appendix~\ref{apx:reproduction_details}

\item {\bf Open access to data and code}
    \item[] Question: Does the paper provide open access to the data and code, with sufficient instructions to faithfully reproduce the main experimental results, as described in supplemental material?
    \item[] Answer: \answerYes{} 
    \item[] Justification: The Source code will be released after acceptance. We also provide a core code of the adaptation process in the supplementary materials.

\item {\bf Experimental setting/details}
    \item[] Question: Does the paper specify all the training and test details (e.g., data splits, hyperparameters, how they were chosen, type of optimizer) necessary to understand the results?
    \item[] Answer: \answerYes{} 
    \item[] Justification: See Section~\ref{sec:exp_setting} and Appendix~\ref{apx:reproduction_details}.

\item {\bf Experiment statistical significance}
    \item[] Question: Does the paper report error bars suitably and correctly defined or other appropriate information about the statistical significance of the experiments?
    \item[] Answer: \answerYes{} 
    \item[] Justification: See Section~\ref{exp:sensitivity} and Appendix~\ref{app:implementation}.

\item {\bf Experiments compute resources}
    \item[] Question: For each experiment, does the paper provide sufficient information on the computer resources (type of compute workers, memory, time of execution) needed to reproduce the experiments?
    \item[] Answer: \answerYes{} 
    \item[] Justification: See Appendix~\ref{apx:reproduction_details}.
    
\item {\bf Code of ethics}
    \item[] Question: Does the research conducted in the paper conform, in every respect, with the NeurIPS Code of Ethics \url{https://neurips.cc/public/EthicsGuidelines}?
    \item[] Answer: \answerYes{} 
    \item[] Justification: 

\item {\bf Broader impacts}
    \item[] Question: Does the paper discuss both potential positive societal impacts and negative societal impacts of the work performed?
    \item[] Answer: \answerNA{} 
    \item[] Justification:
    
\item {\bf Safeguards}
    \item[] Question: Does the paper describe safeguards that have been put in place for responsible release of data or models that have a high risk for misuse (e.g., pre-trained language models, image generators, or scraped datasets)?
    \item[] Answer: \answerNA{} 
    \item[] Justification: 

\item {\bf Licenses for existing assets}
    \item[] Question: Are the creators or original owners of assets (e.g., code, data, models), used in the paper, properly credited and are the license and terms of use explicitly mentioned and properly respected?
    \item[] Answer: \answerYes{} 
    \item[] Justification: See Appendix~\ref{apx:reproduction_details}.

\item {\bf New assets}
    \item[] Question: Are new assets introduced in the paper well documented and is the documentation provided alongside the assets?
    \item[] Answer: \answerNA{} 
    \item[] Justification: 

\item {\bf Crowdsourcing and research with human subjects}
    \item[] Question: For crowdsourcing experiments and research with human subjects, does the paper include the full text of instructions given to participants and screenshots, if applicable, as well as details about compensation (if any)? 
    \item[] Answer: \answerNA{} 
    \item[] Justification: 

\item {\bf Institutional review board (IRB) approvals or equivalent for research with human subjects}
    \item[] Question: Does the paper describe potential risks incurred by study participants, whether such risks were disclosed to the subjects, and whether Institutional Review Board (IRB) approvals (or an equivalent approval/review based on the requirements of your country or institution) were obtained?
    \item[] Answer: \answerNA{} 
    \item[] Justification: 

\item {\bf Declaration of LLM usage}
    \item[] Question: Does the paper describe the usage of LLMs if it is an important, original, or non-standard component of the core methods in this research? Note that if the LLM is used only for writing, editing, or formatting purposes and does \emph{not} impact the core methodology, scientific rigor, or originality of the research, declaration is not required.
    \item[] Answer: \answerNA{} 
    \item[] Justification: 

\end{enumerate}

\end{document}